\pdfoutput=1
\RequirePackage{fix-cm}
\documentclass[10pt,twocolumn,letterpaper]{article}
\usepackage[pagenumbers]{cvpr}
\usepackage[T1]{fontenc}
\usepackage{graphicx}
\usepackage{amsmath,amssymb}
\usepackage{booktabs,array,tabularx,colortbl}
\definecolor{oursrowgray}{gray}{0.88}
\usepackage{etoolbox}
\usepackage{microtype}
\usepackage{xurl}
\usepackage{listings}
\lstdefinestyle{annotationinput}{basicstyle=\ttfamily\scriptsize,columns=fullflexible,keepspaces=true,breaklines=true,breakatwhitespace=false,breakindent=0pt,showstringspaces=false,tabsize=2,aboveskip=6pt,belowskip=6pt,linewidth=\linewidth}

\makeatletter
\ifdefined\Gread@transgrouptrue
  \let\Gread@transgrouptrue\Gread@transgroupfalse
\fi
\makeatother

\definecolor{cvprblue}{rgb}{0.21,0.49,0.74}
\usepackage[breaklinks,colorlinks,allcolors=cvprblue]{hyperref}
\hypersetup{
  pdftitle={Event-Guided Preference Optimization for Laboratory Video Generation},
  pdfauthor={Ruofei Bai, Enze Ye, He Sun}
}
\title{Event-Guided Preference Optimization for Laboratory Video Generation}
\makeatletter
\patchcmd{\@maketitle}{\vskip .375in}{\vskip 0pt}{}{}
\patchcmd{\@maketitle}{\vspace*{24pt}}{\vspace*{12pt}}{}{}
\patchcmd{\@maketitle}{\vspace*{12pt}\end{center}}{\vspace*{4pt}\end{center}}{}{}
\makeatother
\author{%
Ruofei Bai\textsuperscript{1,\dag}\qquad
Enze Ye\textsuperscript{2,3,\dag}\qquad
He Sun\textsuperscript{2,3,4,*}\\[5pt]
{\normalsize
\begin{tabular}{@{}c@{}}
\textsuperscript{1}\,School of Psychological and Cognitive Sciences\\
\textsuperscript{2}\,College of Future Technology\\
\textsuperscript{3}\,National Biomedical Imaging Center\\
\textsuperscript{4}\,Center for BioMed-X Research, Academy for Advanced Interdisciplinary Studies\\[1pt]
Peking University, Beijing, China
\end{tabular}}\\[5pt]
{\small \textsuperscript{\dag}\,These authors contributed equally.\qquad
\textsuperscript{*}\,Corresponding author: \href{mailto:hesun@pku.edu.cn}{hesun@pku.edu.cn}}}

\begin{document}
\maketitle
\begin{abstract}
Scaling video-driven laboratory automation requires diverse laboratory videos, yet collecting them remains costly, and existing datasets offer limited coverage. General video generators offer a scalable alternative, but domain mismatch and physical and temporal inconsistencies limit their reliability in laboratory settings. These limitations are particularly consequential in laboratory manipulations, where even subtle errors can lead to procedural failures and compromise safety. Here we introduce VIAL, an event-guided preference optimization framework for laboratory video generation. VIAL constructs preference pairs using real videos as preferred samples and their reconstructions obtained through latent re-noising and denoising as dispreferred samples. A vision-language model (VLM) compares each pair to identify error events and localize them in space and time. These spatiotemporal annotations guide an event-guided direct preference optimization (DPO) loss that focuses training on the identified error regions. Using Wan2.2-TI2V-5B as the backbone, VIAL improves video quality and consistency, achieving the best scores on seven of nine metrics from VBench, VideoAlign, and VideoScore2. Furthermore, on Level 1 (L1) tasks from LabInstruct, a benchmark for evaluating procedural correctness of laboratory videos, VIAL achieves completion and overall scores of 22.15 and 18.86, surpassing the strongest baseline by 1.82 and 0.78 points, respectively.
\end{abstract}

\section{Introduction}
\label{sec:introduction}

\begin{figure*}[t]
    \centering
    \includegraphics[width=\textwidth]{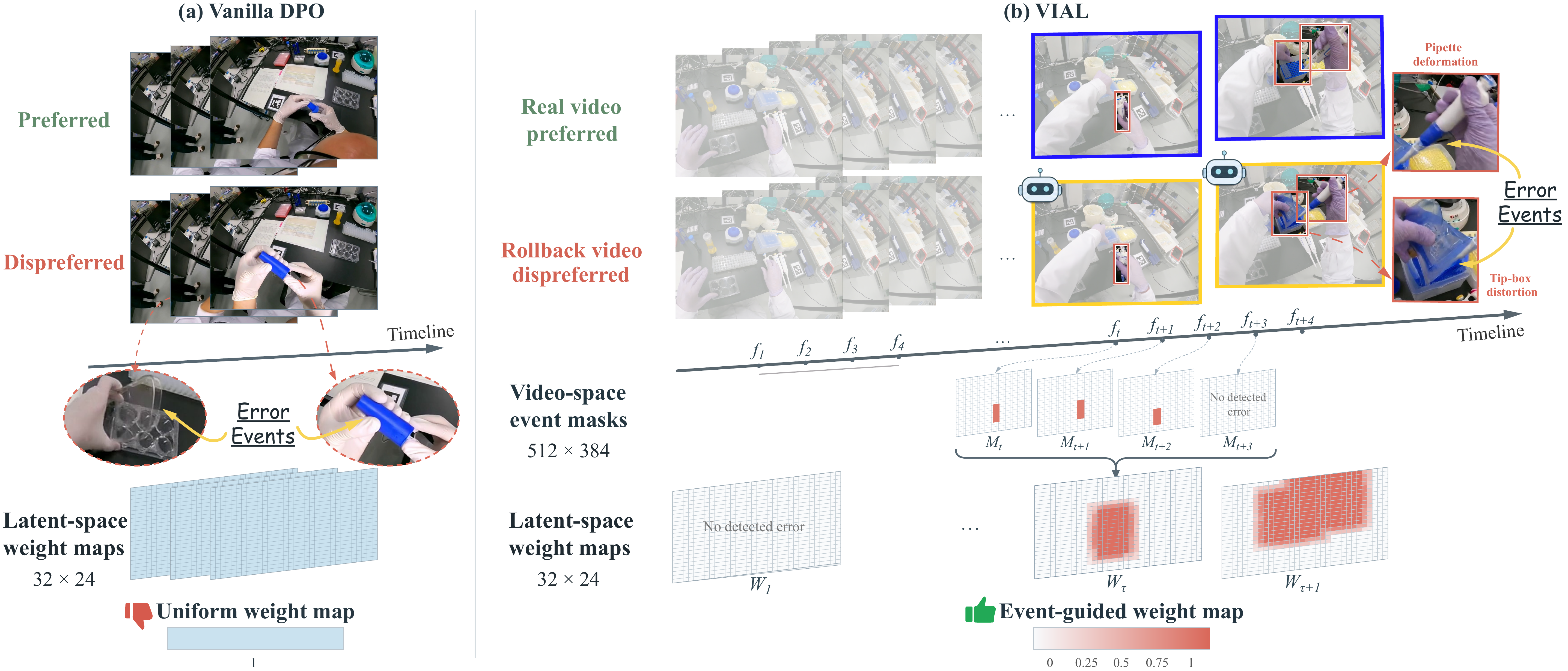}
    \caption{\textbf{Event-guided preference supervision.}
(a) Vanilla DPO uses a uniform weight map.
(b) VIAL pairs real preferred videos with rollback-based reconstructions as dispreferred samples.
A VLM localizes error events frame-by-frame, shown as red boxes, to form binary video-space event masks $M_t$.
Four-frame temporal unions, spatial averaging over $16\times16$ pixel bins, and two-cell spatial dilation on the latent grid produce event-guided weight maps $W_\tau$.
These maps weight prediction errors for both samples in the event-guided DPO loss.}
\label{fig:vial_overview}
\end{figure*}

Video generation is emerging as a source of synthetic visual experience for embodied AI, supporting robot learning, action planning, and generalization~\cite{unisim,internw0}.
Such videos could also support procedural teaching and immersive training in virtual and augmented reality (VR/AR).
In laboratories, these applications could support both practical instruction and automation that reduces human exposure to hazardous materials and enables high-throughput, reproducible experimentation~\cite{autolab,roboculture}.
However, both applications depend on diverse, reliable real-world laboratory demonstrations, which remain scarce.
Existing laboratory video datasets, such as FineBio~\cite{finebio} and InternW0's EgoLab~\cite{internw0}, contain only tens to hundreds of hours of domain-specific footage, covering limited combinations of procedures, instruments, and environments. 

Synthetic video generation offers a scalable means of augmenting limited real-world demonstrations~\cite{unisim}. Recent video foundation models have made substantial progress in visual realism and motion coherence~\cite{wan, cogvideox}, but their capabilities do not readily transfer to specialized laboratory objects, manipulations, and physical interactions~\cite{labinstruct}. Beyond domain mismatch, generated videos frequently exhibit physical inconsistencies and temporal errors, as highlighted by recent evaluations of physical realism and laboratory procedures~\cite{phygenbench,videophy2,labinstruct}. In laboratory settings, these failures can undermine both procedural correctness and safety, even when the overall video appears plausible. For example, a pipette tip may fail to enter the target microcentrifuge tube, leaving the instructed insertion incomplete despite plausible overall motion.
Such errors may reduce the usefulness of generated videos as training data for downstream models.

Pretrained video generators can be adapted to a target domain through supervised fine-tuning (SFT) on domain-specific demonstrations or preference alignment, such as direct preference optimization (DPO)~\cite{dpo,flowdpo}. Recent work improves generation quality through finer-grained preference supervision. DenseDPO~\cite{densedpo} assigns segment-level preferences to temporally aligned reconstructions, LocalDPO~\cite{localdpo} learns from regions reconstructed under randomly generated spatiotemporal masks, and cIPO~\cite{cipo} selects temporal windows with large latent reconstruction errors. However, laboratory procedures are sensitive to subtle errors in object handling and interactions, which these supervision strategies may not reliably prioritize. This motivates event-guided preference optimization that focuses training on errors affecting procedural correctness and safety.

We introduce VIAL (Video generation for Intelligent Automated Laboratories), an event-guided preference optimization framework for laboratory video generation. As illustrated in Fig.~\ref{fig:vial_overview}, VIAL uses real videos as preferred samples, providing preference supervision grounded in real laboratory demonstrations. It constructs corresponding dispreferred samples by adding noise to the real-video latents and denoising them to reconstruct the videos. A vision-language model (VLM) compares each reconstructed video with its real counterpart to identify error events and annotate their spatial locations and temporal intervals. We map these annotations to an event-guided weight map in latent space, guiding a DPO loss that focuses preference optimization on the annotated error regions in both preferred and dispreferred samples. Experiments show that VIAL improves video quality and consistency on VBench, VideoAlign, and VideoScore2. On LabInstruct~\cite{labinstruct}, a benchmark for evaluating procedural correctness of laboratory videos, VIAL achieves higher completion and overall scores on 82 Level 1 (L1) tasks, each comprising a four-second video. These results establish VIAL as an effective approach to generating procedurally consistent laboratory videos, advancing data-driven, video-based laboratory automation.

\section{Related Work}
\label{sec:related_work}

\subsection{Wet-Lab Automation and Video Resources}
Wet-laboratory automation integrates robotic manipulation, experimental planning, and closed-loop feedback~\cite{autolab}. RoboCulture~\cite{roboculture} supports biological workflows such as liquid handling and cell culture, while InternW0~\cite{internw0} jointly models future video and robot actions, with applications in laboratory synthesis and quantitative pipetting. Complementary video resources support learning and evaluation in these environments. FineBio~\cite{finebio}, the laboratory subset of EgoExoLearn~\cite{egoexolearn}, and InternW0's EgoLab~\cite{internw0} provide tens to hundreds of hours of real laboratory demonstrations with action and procedural annotations. For evaluation in laboratory settings, LabSuperVision~\cite{labos} and ExpVid~\cite{expvid} assess understanding of real laboratory videos, covering action recognition, procedural understanding, error detection, and scientific reasoning. For generated laboratory videos, LabInstruct~\cite{labinstruct} jointly evaluates visual quality, task completion, and procedural correctness.

\subsection{Preference Alignment for Video Generation}
Limited laboratory video data motivates adapting pretrained generators. Beyond supervised fine-tuning, preference- and reward-guided methods provide additional supervision for generation quality. InstructVideo~\cite{instructvideo} uses learned rewards, while Diffusion-DPO~\cite{diffusiondpo} and Flow-DPO~\cite{flowdpo} optimize directly from preference pairs. For preference construction, RealDPO~\cite{realdpo} compares real and generated videos, while OnlineVPO~\cite{onlinevpo} generates preference samples during training. Finer-grained approaches further localize supervision: DenseDPO~\cite{densedpo} assigns segment-level preferences to temporally aligned reconstructions, LocalDPO~\cite{localdpo} pairs real videos with reconstructions under random spatiotemporal masks, and cIPO~\cite{cipo} concentrates optimization on temporal windows with large latent reconstruction errors. However, these supervision strategies may overlook subtle errors that compromise task completion in laboratory procedures.

\subsection{Quality and Consistency of Generated Videos}
Video generation requires physical plausibility, temporal coherence, and consistent object identity.
PhyT2V~\cite{phyt2v}, PhysGen~\cite{physgen}, and PhyCo~\cite{phyco} address physical plausibility, while StreamingT2V~\cite{streamingt2v}, DreamVideo~\cite{dreamvideo}, and Phantom~\cite{phantom} target temporal coherence or identity preservation.
Complementary benchmarks assess these capabilities.
VBench~\cite{vbench} evaluates visual quality, temporal consistency, and semantic alignment.
VideoAlign~\cite{flowdpo} provides learned rewards for visual quality, motion quality, and text--video alignment, while VideoScore2~\cite{videoscore2} assesses visual quality, text alignment, and physical/common-sense consistency.
PhyGenBench~\cite{phygenbench} and VideoPhy-2~\cite{videophy2} focus on physical plausibility.
For laboratory videos, evaluation must also determine whether objects retain their functional structures, tools interact with the correct targets, and the instructed operations are completed.

\section{Preliminaries}
\label{sec:preliminaries}

Given an initial frame $f_0$ and a textual manipulation instruction $p$, we consider laboratory video generation conditioned on $c=(f_0,p)$.
The goal is to generate a video $x$ that depicts the instructed manipulation and its observable outcome.

\subsection{Flow-Based Video Generation}
Latent-space video generators use a video variational autoencoder (VAE), whose encoder $\mathcal E$ maps videos to latents and decoder $\mathcal D$ reconstructs videos.
Flow-based models learn a conditional velocity field in this latent space~\cite{flowmatching,flowdpo}.
Given a clean video latent $z$ and Gaussian noise $\epsilon\sim\mathcal N(0,I)$, the linear interpolation and target velocity are
\begin{equation}
z_s=(1-s)z+s\epsilon,\qquad u=\epsilon-z,\qquad s\in(0,1).
\label{eq:prelim_flow}
\end{equation}
The continuous noise level $s$ ranges from the data endpoint $s=0$ to the noise endpoint $s=1$.
For generation conditioned on an initial frame and a textual manipulation instruction, the initial-frame latent remains fixed as the visual condition, and the interpolation applies only to subsequent latent positions.
During training, we sample $s$ and $\epsilon$ and optimize the velocity predictor $v_\theta$, with trainable parameters $\theta$, using the conditional flow-matching objective
\begin{equation}
\mathcal L_{\mathrm{FM}}(\theta)
=\mathbb E_{(z,c),s,\epsilon}
\left[\left\|v_\theta(z_s,s,c)-u\right\|_2^2\right].
\label{eq:prelim_flow_loss}
\end{equation}
The loss is computed only over these subsequent latent positions.
At inference, these positions are initialized with Gaussian noise and updated by numerically integrating $\mathrm d z_s/\mathrm d s=v_\theta(z_s,s,c)$ from $s=1$ to $s=0$, conditioned on $c$, while the initial-frame latent remains fixed.
The resulting latent is decoded into a video by $\mathcal D$.

\subsection{Direct Preference Optimization}
DPO learns from preferred samples $x^+$ and dispreferred samples $x^-$ relative to a frozen reference with parameters $\theta_{\mathrm{ref}}$~\cite{dpo}.
Let $\pi_\theta(x\,\vert\,c)$ and $\pi_{\theta_{\mathrm{ref}}}(x\,\vert\,c)$ denote the distributions induced by the trainable and reference generators, respectively.
Standard DPO minimizes
\begin{equation}
\begin{aligned}
\mathcal L_{\mathrm{DPO}}
&=-\mathbb E\log\sigma(\beta A_\theta),\\
A_\theta
&=\log\frac{\pi_\theta(x^+\,\vert\,c)}{\pi_{\theta_{\mathrm{ref}}}(x^+\,\vert\,c)}
-\log\frac{\pi_\theta(x^-\,\vert\,c)}{\pi_{\theta_{\mathrm{ref}}}(x^-\,\vert\,c)}.
\end{aligned}
\label{eq:prelim_dpo}
\end{equation}
The expectation is over conditioned preference pairs $(c,x^+,x^-)$, $\sigma$ is the sigmoid function, and $\beta>0$ controls the preference scale.
Diffusion- and flow-based adaptations use differences in prediction errors between preferred and dispreferred samples, measured relative to a frozen reference, to construct surrogate preference objectives~\cite{diffusiondpo,flowdpo}.

\section{Methodology}
\label{sec:methodology}

\begin{figure*}[t]
    \centering
    \includegraphics[width=\textwidth]{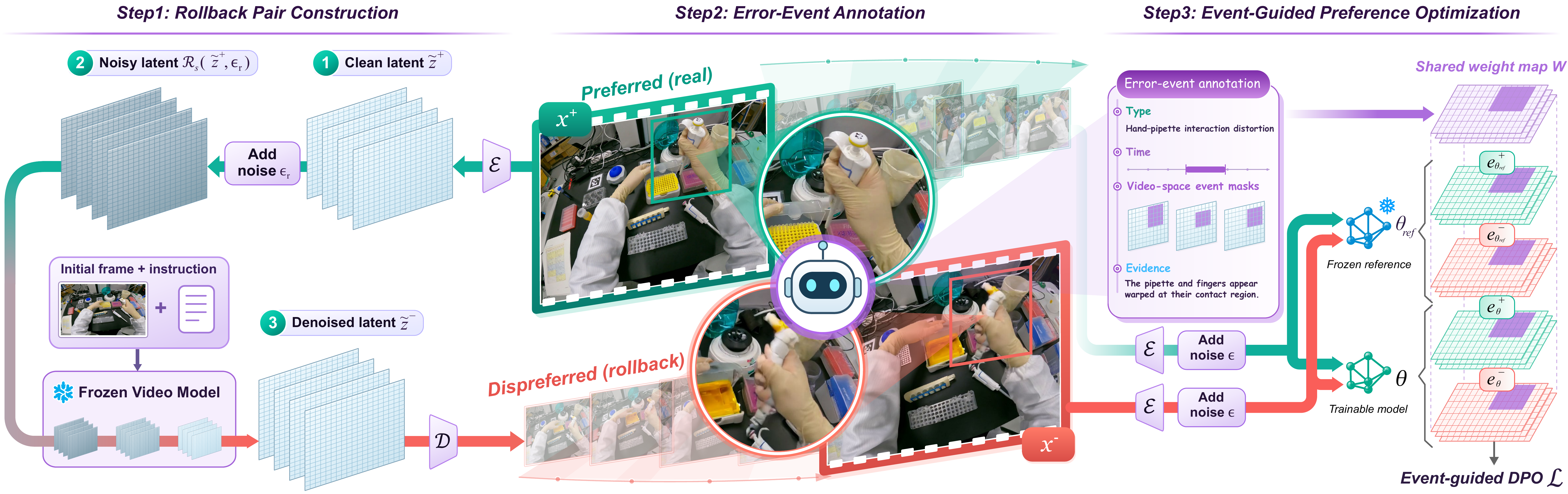}
    \caption{%
\textbf{VIAL training pipeline.}
\textbf{Step 1: Rollback-based preference pair construction.}
Real videos serve as preferred samples, and a frozen reference generator produces candidate dispreferred samples through latent re-noising and denoising.
\textbf{Step 2: Error-event annotation.}
A VLM compares each pair to identify error events and annotate their categories, spatial locations, temporal intervals, and supporting evidence.
\textbf{Step 3: Event-guided preference optimization.}
The annotations are mapped to an event-guided weight map $W$, shared by both samples, which weights prediction errors from the trainable and frozen reference generators in the event-guided DPO loss.}
    \label{fig:vial_pipeline}
\end{figure*}

VIAL is an event-guided preference optimization framework for laboratory video generation.
Given an initial frame and a textual instruction, VIAL aims to generate a video that faithfully depicts the manipulation specified by the instruction and its resulting outcome.
Figure~\ref{fig:vial_pipeline} illustrates the three stages, detailed below: rollback-based preference pair construction (Sec.~\ref{sec:rollback}), automated error-event annotation and pair selection (Sec.~\ref{sec:annotation}), and event-guided preference optimization (Sec.~\ref{sec:regional_dpo}).

\subsection{Rollback-based Preference Pair Construction}
\label{sec:rollback}

We construct candidate preference pairs using real videos $x^+$ as preferred samples and their rollback-based reconstructions $x^-$ as candidate dispreferred samples~\cite{cipo}.
Given a real video $x^+$, we apply the shared video preprocessing $\mathcal P$, including resizing and cropping, and encode it as $\tilde z^+=\mathcal E(\mathcal P(x^+))$.
The rollback operator adds Gaussian noise $\epsilon_{\mathrm r}\sim\mathcal N(0,I)$ to reach an intermediate noise level $s$, yielding $\mathcal R_s(\tilde z^+,\epsilon_{\mathrm r})=(1-s)\tilde z^++s\epsilon_{\mathrm r}$.
Conditioned on $c=(f_0,p)$, the frozen reference generator performs rollback-based reconstruction by integrating the learned velocity field from $s$ to $0$, producing $\tilde z^-=\mathcal G_{\theta_{\mathrm{ref}}}(\mathcal R_s(\tilde z^+,\epsilon_{\mathrm r}),s,c)$.
Decoding gives the candidate dispreferred video $x^-=\mathcal D(\tilde z^-)$.
The initial-frame latent remains fixed throughout noising and reconstruction.
Preprocessing details are provided in Supplementary Sec.~\ref{sec:supp_training}.

\subsection{Automated Error-Event Annotation}
\label{sec:annotation}

An error event is a visually identifiable error involving a laboratory object or interaction, localized in space and time.
We use a VLM to compare each rollback-based reconstruction with its real preferred counterpart frame by frame, identifying error events and annotating their categories, spatial locations, and temporal intervals. For each error event indexed by $q$, the VLM produces an annotation
\begin{equation}
\begin{aligned}
a_q&=\left(y_q,[t_q^{\mathrm{start}},t_q^{\mathrm{end}}],\mathcal B_q,r_q^+,r_q^-\right),\\
\mathcal B_q&=\{(t,B_q(t))\}.
\end{aligned}
\label{eq:annotation}
\end{equation}
Here, $t$ indexes video frames, $y_q$ denotes the error category, $[t_q^{\mathrm{start}},t_q^{\mathrm{end}}]$ specifies the affected video frames, and $\mathcal B_q$ contains bounding boxes $B_q(t)$ at annotated frames $t$ within the event interval.
The textual observations $r_q^+$ and $r_q^-$ describe the corresponding content in the preferred and dispreferred videos, providing comparative evidence for the identified error.

We retain candidate pairs with at least one identifiable error event.
The annotation prompt and settings, error-category catalog, and pair-selection statistics are provided in Supplementary Sec.~\ref{sec:supp_annotation_protocol}.

\subsection{Event-Guided Preference Optimization}
\label{sec:regional_dpo}

\paragraph{Mapping error-event annotations to latent space.}
For each retained pair, we construct binary video-space event masks from the error-event annotations $\{a_q\}$.
We adjust the annotated boxes $B_q(t)$ to match the video resizing and cropping in $\mathcal P$, obtaining $\widetilde B_q(t)$, which is empty when no valid box is annotated at frame $t$.
At each frame, pixels inside any annotated error-event box receive a value of one, and all other pixels receive zero:
\begin{equation}
M_{t,h,w}
=\max_q\mathbf 1\!\left[(h,w)\in\widetilde B_q(t)\right],
\label{eq:event_video_mask}
\end{equation}
where $(h,w)$ indexes video pixels.

\begin{figure}[t]
\centering
\includegraphics[width=\columnwidth]{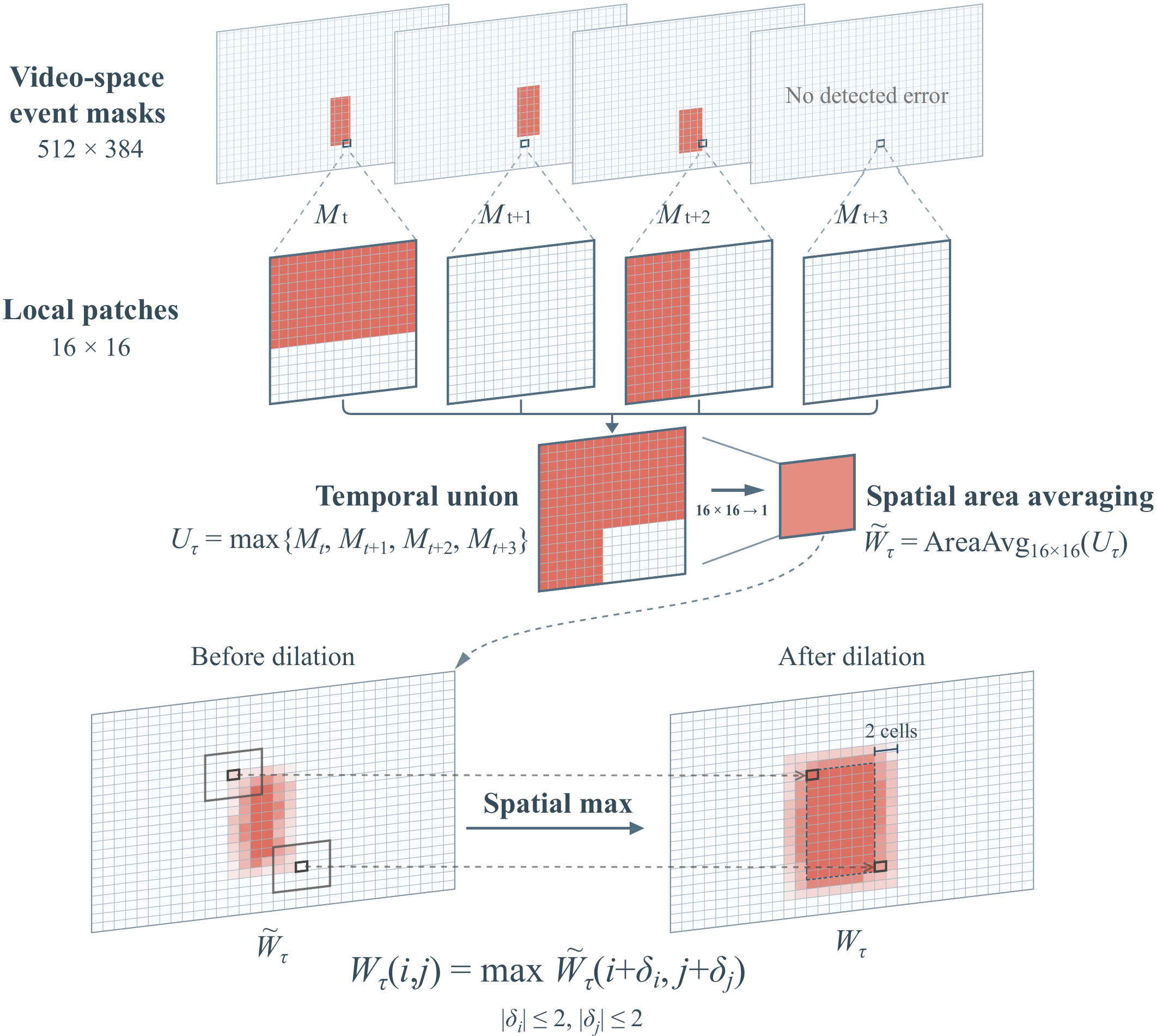}
\caption{\textbf{Mapping error-event annotations to latent-space weight maps.}
Binary video-space event masks $M_t$ mark annotated error regions in each frame.
For the Wan2.2-TI2V-5B backbone, we align the mapping with the VAE's fourfold temporal and sixteenfold spatial compression.
The union of four consecutive non-conditioning frame masks forms the temporal-union mask $U_\tau$.
Averaging each $16\times16$ pixel block produces one entry of the latent coverage map $\widetilde W_\tau$.
A spatial maximum over a $5\times5$ latent neighborhood expands the support by two cells per side, producing the event-guided weight map $W_\tau$.
These weight maps are shared by the preferred and dispreferred samples; the conditioning latent frame has zero weight.}
\label{fig:event_latent_mapping}
\end{figure}

Video VAEs compress videos along the temporal and spatial dimensions.
For our Wan2.2-TI2V-5B backbone, the VAE compresses time by a factor of 4 and each spatial dimension by a factor of 16. We exclude the initial conditioning frame $f_0$ and group the remaining consecutive frame masks into non-overlapping sets of four. As illustrated in Fig.~\ref{fig:event_latent_mapping}, we take the union of the binary masks within each group to obtain the temporal-union mask $U_\tau$ for latent-frame index $\tau$, then average over $16\times16$ pixel bins to obtain the latent coverage map $\widetilde W_\tau$. We expand its spatial support by two latent-grid cells per side to obtain the final event-guided weight map $W\in[0,1]^{T_z\times H_z\times W_z}$:
\begin{equation}
W_{\tau,i,j}
=\max_{|\delta_i|,|\delta_j|\leq2}
\widetilde W_{\tau,i+\delta_i,j+\delta_j},
\label{eq:event_latent_mapping}
\end{equation}
The slice $W_\tau$ contains the loss weights for latent frame $\tau$; each entry $W_{\tau,i,j}$ weights latent position $(\tau,i,j)$.
Here, $T_z,H_z,W_z$ are the latent temporal and spatial dimensions, $(i,j)$ indexes latent spatial positions and $\delta_i,\delta_j$ are integer spatial offsets.
The maximum is taken only over valid latent-grid indices.
We select a dilation radius of two latent-grid cells based on the latent-response energy coverage analysis in Sec.~\ref{sec:analysis}. Rollback-based reconstruction helps preserve scene layout, allowing us to share the weight map $W$ between paired videos and across latent channels, with $W_{0,i,j}=0$ for the conditioning latent frame.
We retain for optimization only pairs with nonzero total weight
after preprocessing and exclusion of the conditioning frame,
i.e., $\sum_{\tau,i,j} W_{\tau,i,j} > 0$.
Mapping details are provided in Supplementary Sec.~\ref{sec:supp_event_optimization}.

\paragraph{Event-guided preference objective.}
We use the weight map $W$ to weight the prediction errors of both samples when computing the preference objective. We re-encode the paired videos as training latents $z^\pm\in\mathbb R^{C\times T_z\times H_z\times W_z}$ with $C$ channels and apply the flow interpolation to non-conditioning latent positions:
\begin{equation}
\begin{aligned}
z^\pm&=\mathcal E\!\left(\mathcal P(x^\pm)\right),\\
z_s^\pm&=(1-s)z^\pm+s\epsilon,
\qquad u^\pm=\epsilon-z^\pm.
\end{aligned}
\label{eq:paired_flow_inputs}
\end{equation}
Both samples use the same sampled noise $\epsilon$ and noise level $s$.
The velocity predictor $v_\theta$ predicts the velocity from each noisy latent $z_s^\pm$, conditioned on $c$.
We weight the squared prediction errors with the entries of $W$:
\begin{equation}
e_\theta^\pm
=\frac{\displaystyle\sum_{\tau,i,j}W_{\tau,i,j}
\left\|
v_\theta(z_s^\pm,s,c)_{\tau,i,j}-u^\pm_{\tau,i,j}
\right\|_2^2}
{\displaystyle C\sum_{\tau,i,j}W_{\tau,i,j}}.
\label{eq:regional_error}
\end{equation}
We then compute $e_{\theta_{\mathrm{ref}}}^\pm$ using the frozen reference generator with the same inputs, targets, and weight map.
The reference-relative preference score is
\begin{equation}
\Delta_\theta^W
=(e_\theta^--e_\theta^+)
-(e_{\theta_{\mathrm{ref}}}^--e_{\theta_{\mathrm{ref}}}^+).
\label{eq:preference_improvement}
\end{equation}
Positive values indicate a larger prediction-error gap favoring the preferred sample relative to the reference. To limit drift on preferred samples, we introduce a preferred-sample preservation penalty~\cite{smaug,cipo}:
\begin{equation}
p_\theta^+=\max\!\left(0,e_\theta^+-e_{\theta_{\mathrm{ref}}}^+\right).
\label{eq:preservation_penalty}
\end{equation}
Our final training loss is
\begin{equation}
\mathcal L
=-\mathbb E\!\left[
\log\sigma\!\left(\beta\left[\Delta_\theta^W-\lambda p_\theta^+\right]\right)
\right].
\label{eq:final_objective}
\end{equation}
The expectation is over retained preference pairs, noise levels, and Gaussian noise, and $\lambda\geq0$ controls the strength of the preferred-sample preservation penalty.

\section{Experiments}
\label{sec:experiments}

\subsection{Experimental Setup}
\label{sec:experimental_setup}

\paragraph{Training data and settings.}
We use Wan2.2-TI2V-5B~\cite{wan} with a 50-step inference schedule and a spatial resolution of $512\times384$ pixels.
For SFT, we split 11.57 hours of video data from FineBio~\cite{finebio} and EgoExoLearn~\cite{egoexolearn} into training, validation, and test sets containing 18,907, 1,188, and 1,188 clips, respectively.
During SFT, we perform full-parameter fine-tuning for 20 epochs using AdamW with a learning rate of $10^{-6}$, a batch size of 16, and an exponential moving average (EMA) decay of 0.9999.

For event-guided preference optimization, we construct candidate pairs from the SFT training, validation, and test splits following Sec.~\ref{sec:rollback}.
Based on qualitative comparisons in Supplementary Fig.~\ref{fig:supp_rollback_depth}, we re-noise the real-video latents to schedule index 10 and reconstruct them using the remaining 40 steps.
We use gpt-6.1-sol for automated error-event annotation and retain pairs with clearly identifiable errors.
The resulting training, validation, and test sets contain 5,909, 530, and 516 pairs, respectively.
The annotation details and cost are provided in Supplementary Sec.~\ref{sec:supp_annotation_protocol}.
The trainable and frozen reference generators are initialized from the same SFT checkpoint.
VIAL uses full-parameter fine-tuning for 10 epochs with a learning rate of $10^{-7}$, a batch size of 16, $\beta=320$, and $\lambda=1$.

\paragraph{Compared methods.}
We compare VIAL with the pretrained base model, SFT, DPO, cIPO~\cite{cipo}, DenseDPO~\cite{densedpo}, and LocalDPO~\cite{localdpo}, all using Wan2.2-TI2V-5B as the backbone.
For comparison with event-guided weighting, DPO weights all regions uniformly, cIPO selects high-reconstruction-error temporal windows, and LocalDPO uses random spatiotemporal masks.
All preference-based methods use the same 5,909 training pairs with the VAE frozen.
The baselines follow the training configurations in their respective original papers.
Details are provided in Supplementary Sec.~\ref{sec:supp_training}.
\subsection{Video Generation Quality and Consistency}
\label{sec:quantitative_qualitative}

\begin{figure*}[t]
\centering
\IfFileExists{figures/all_cases.pdf}{%
\includegraphics[width=\textwidth]{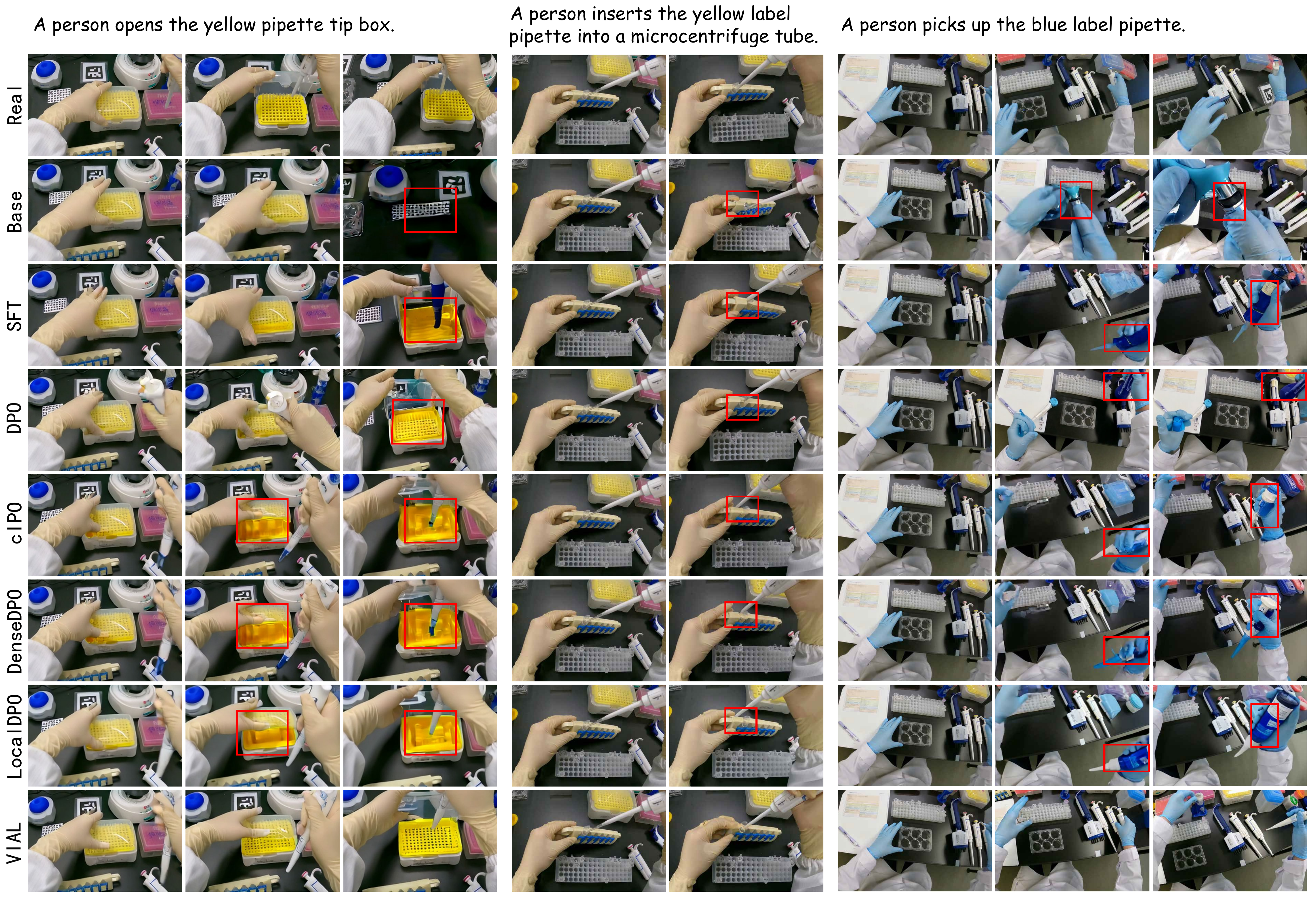}%
}{%
\fbox{\parbox[c][0.30\textheight][c]{0.96\textwidth}{\centeringUpload the qualitative comparison figure as figures/all\_cases.pdf.}}%
}
\caption{Qualitative comparison of generated laboratory videos with real references.
From left to right, VIAL opens the yellow pipette-tip box while retaining its internal rack and regular hole pattern, inserts the pipette tip into the intended microcentrifuge tube, and grasps and lifts the specified blue-labeled pipette.
In these examples, all baselines exhibit errors of varying severity, including missing or poorly reconstructed internal structures of the tip box, failed pipette insertion, and failure to identify and grasp the specified pipette.
Red boxes highlight these errors and instrument deformation.}
\label{fig:vial_qualitative}
\end{figure*}

\paragraph{Qualitative comparison.}
We first qualitatively compare VIAL with the baselines through key-frame visualizations. From left to right, Fig.~\ref{fig:vial_qualitative} shows three tasks: opening a pipette-tip box, inserting a pipette into a microcentrifuge tube, and picking up a pipette.

In the box-opening example, VIAL preserves the yellow internal rack and its regular hole pattern, consistent with the real reference.
DPO retains a recognizable rack but renders its internal details less clearly, while SFT, cIPO, DenseDPO, and LocalDPO depict largely hollow interiors.
The base model fails to produce a coherent box-opening sequence.
In the pipette-insertion example, VIAL places the tip inside the intended microcentrifuge tube, whereas the baselines show misaligned tip--tube interactions.
In the pipette-pickup example, VIAL grasps and lifts the specified blue-labeled pipette despite its initial partial occlusion.
The baselines instead alter the instrument's appearance or grasp a different object, failing to preserve the instructed target throughout the manipulation.

\paragraph{Video quality, alignment, and consistency.}

\begin{table*}[t]
\centering
\fontsize{8.5}{10}\selectfont
\setlength{\tabcolsep}{1.5pt}
\renewcommand{\arraystretch}{1.20}
\caption{Video quality and consistency on 75 in-domain queries across 22 categories.
Scores are averaged across the 75 queries; higher scores are better.
Background, Motion, Subject, Temporal, and Semantic denote the five VBench dimensions.
VideoAlign reports Overall reward.
VideoScore2 reports Visual Quality (VQ), Text Alignment (TA), and Physical/Common-sense Consistency (PC) on a 1--5 scale.
Best and second-best scores are bold and underlined, respectively.}
\label{tab:indomain_video_metrics}
\begin{tabularx}{\textwidth}{@{}l*{9}{>{\centering\arraybackslash}X}@{}}
\toprule
& \multicolumn{5}{c}{\textbf{VBench}} & \textbf{VideoAlign} & \multicolumn{3}{c}{\textbf{VideoScore2}}\\
\cmidrule(lr){2-6}\cmidrule(lr){7-7}\cmidrule(lr){8-10}
\textbf{Method} & \textbf{Background} & \textbf{Motion} & \textbf{Subject} & \textbf{Temporal} & \textbf{Semantic} & \textbf{Overall} & \textbf{VQ} & \textbf{TA} & \textbf{PC}\\
\midrule
Base model & 92.459 & 97.187 & 86.239 & 96.121 & \textbf{23.276} & 1.973 & 3.391 & 3.230 & 3.100\\
SFT & 96.118 & 98.781 & 92.951 & 96.842 & 21.934 & 2.413 & 3.752 & 3.104 & 3.233\\
DPO & \underline{96.175} & \underline{98.924} & \textbf{93.475} & \underline{97.061} & 22.011 & 2.502 & \underline{3.763} & \underline{3.356} & 3.309\\
cIPO~\cite{cipo} & 95.742 & 98.746 & 91.417 & 96.648 & 21.562 & 2.300 & 3.651 & 3.219 & 3.225\\
DenseDPO~\cite{densedpo} & 95.795 & 98.776 & 91.552 & 96.697 & 21.554 & \underline{2.564} & 3.688 & 3.244 & \underline{3.322}\\
LocalDPO~\cite{localdpo} & 95.834 & 98.821 & 91.808 & 96.777 & 21.834 & 1.972 & 3.682 & 3.329 & 3.224\\
\rowcolor{oursrowgray}
\textbf{VIAL (Ours)} & \textbf{96.342} & \textbf{99.002} & \underline{93.392} & \textbf{97.208} & \underline{22.067} & \textbf{2.585} & \textbf{3.795} & \textbf{3.413} & \textbf{3.429}\\
\bottomrule
\end{tabularx}
\end{table*}

\begin{table*}[t]
\centering
\fontsize{8.5}{10}\selectfont
\setlength{\tabcolsep}{1.5pt}
\renewcommand{\arraystretch}{1.20}
\caption{LabInstruct L1 evaluation on 82 tasks after excluding FineBio-derived tasks.
Obj., Act., St., and Phys. denote Object Consistency, Action Fidelity, State Correctness, and Physical Plausibility; their geometric mean gives $S_{\mathrm{core}}$.
Comp. is the completion factor; $G_{\mathrm{scene}}$ and $G_{\mathrm{safety}}$ are scene-consistency and visual-safety gates.
Scores are averaged across tasks and then across three evaluation passes on the same generated videos, on a 0--100 scale ($\uparrow$).
Best and second-best means are bold and underlined, respectively.}
\label{tab:vial_l1_main}
\begin{tabularx}{\textwidth}{@{}l*{9}{>{\centering\arraybackslash}X}@{}}
\toprule
& \multicolumn{5}{c}{\textbf{Core visual quality}} & \multicolumn{4}{c}{\textbf{Completion and validity}}\\
\cmidrule(lr){2-6}\cmidrule(lr){7-10}
\textbf{Method} & \textbf{Obj.} & \textbf{Act.} & \textbf{St.} & \textbf{Phys.} & $S_{\mathrm{core}}$ & \textbf{Comp.} & $G_{\mathrm{scene}}$ & $G_{\mathrm{safety}}$ & \textbf{Overall}\\
\midrule
Base model & 81.53 & 31.29 & 53.33 & 74.59 & 53.64 & 6.91 & \textbf{94.72} & 87.80 & 5.73\\
SFT & 87.11 & 33.90 & 56.49 & 77.51 & 57.15 & 12.40 & \underline{93.09} & 93.09 & 11.10\\
DPO & 85.68 & 35.95 & 55.87 & 78.14 & 57.55 & 11.18 & 92.68 & \textbf{95.93} & 9.50\\
cIPO~\cite{cipo} & \underline{87.37} & \underline{41.59} & 59.63 & 79.81 & \underline{61.48} & \underline{20.33} & 92.28 & 89.84 & \underline{18.08}\\
DenseDPO~\cite{densedpo} & 87.26 & 41.02 & 58.93 & \underline{81.31} & 61.16 & 18.29 & 92.68 & 90.65 & 16.26\\
LocalDPO~\cite{localdpo} & 87.17 & 39.01 & \textbf{61.58} & 80.37 & 61.07 & 18.29 & 90.24 & \underline{95.53} & 16.48\\
\rowcolor{oursrowgray}
\textbf{VIAL (Ours)} & \textbf{90.53} & \textbf{42.02} & \underline{61.29} & \textbf{81.87} & \textbf{62.98} & \textbf{22.15} & \underline{93.09} & 91.87 & \textbf{18.86}\\
\bottomrule
\end{tabularx}
\end{table*}

To complement the qualitative assessment, we quantitatively evaluate video quality, instruction alignment, and temporal and physical consistency.
We curate 75 video-generation queries from videos unused in SFT or DPO training and validation, covering 22 laboratory operation categories, with selection details provided in Supplementary Sec.~\ref{sec:supp_evaluation}.
Each query consists of an initial frame and a manipulation instruction, paired with a real reference video.
The task categories and queries are listed in Supplementary Table~\ref{tab:supp_indomain_queries}.

We evaluate the generated videos using VBench~\cite{vbench}, VideoAlign~\cite{flowdpo}, and VideoScore2~\cite{videoscore2}.
We report five VBench dimensions: background consistency, motion smoothness, subject consistency, temporal flickering, and overall semantic consistency.
VideoAlign provides an overall reward combining visual quality, motion quality, and text--video alignment.
VideoScore2 reports Visual Quality (VQ), which assesses clarity, smoothness, and visual artifacts; Text Alignment (TA), which assesses agreement with the instruction; and Physical/Common-sense Consistency (PC), which assesses the plausibility of depicted objects, motions, and interactions.
For each metric, we report the average score across all 75 tasks.

Table~\ref{tab:indomain_video_metrics} shows that VIAL achieves the highest scores on seven of the nine reported metrics.
Its VBench Background, Motion, and Temporal scores reach 96.342, 99.002, and 97.208, respectively, while its Subject and Semantic scores rank second.
VIAL also achieves a VideoAlign Overall score of 2.585 and VideoScore2 VQ, TA, and PC scores of 3.795, 3.413, and 3.429, respectively, outperforming all compared baselines on these four metrics.
These results indicate improvements in visual stability, instruction alignment, and physical consistency.
Evaluation details and seed sensitivity analysis are provided in Supplementary Sec.~\ref{sec:supp_evaluation}.

\subsection{Laboratory Procedural Evaluation}
\label{sec:procedural_evaluation}

\paragraph{LabInstruct Level 1.}
We next evaluate on LabInstruct~\cite{labinstruct}, an external benchmark for evaluating procedural correctness of laboratory videos, covering instrument operation, liquid handling, and container manipulation. Its Level 1 (L1) and Level 2 (L2) tasks target four-second single-operation videos and twelve-second multi-step videos, respectively. We evaluate L1 tasks because their short operations resemble our training clips.
We exclude FineBio-derived tasks due to overlap with our training data, leaving 82 tasks. Differences in procedures, equipment, and scenes allow us to assess generalization beyond the data used for SFT and preference training.

Following its protocol, gpt-6.1-sol evaluates frames sampled at four frames per second (FPS) for Object Consistency, Action Fidelity, State Correctness, and Physical Plausibility, whose geometric mean gives the core score $S_{\mathrm{core}}$.
A completion factor measures fulfillment of critical requirements, while scene-consistency and visual-safety gates check workspace continuity and safe handling.
Their product with $S_{\mathrm{core}}$ gives the per-video Overall score.
We evaluate the same generated videos three times and report the mean of the task-averaged scores.

As shown in Table~\ref{tab:vial_l1_main}, VIAL achieves Completion and Overall scores of $22.15$ and $18.86$, exceeding cIPO, the strongest baseline on both metrics, by 1.82 and 0.78 points, respectively.
VIAL also achieves the highest core score of $62.98$, with the highest means in Object Consistency, Action Fidelity, and Physical Plausibility, and the second-highest mean in State Correctness. These results indicate improved procedural quality and completion.
Detailed scoring procedures and seed sensitivity analysis are provided in Supplementary Sec.~\ref{sec:supp_evaluation}.

\paragraph{In-domain laboratory benchmark.}
\label{sec:indomain_evaluation}
LabInstruct differs from our training data in procedures, equipment, and scenes.
We therefore construct a task-specific evaluation on the same 75 FineBio test queries to assess VIAL in the laboratory domain represented in training.
For each task, we define a rubric assessing video quality and instruction following.
The system prompt and examples of task-specific rubrics are provided in Supplementary Sec.~\ref{sec:supp_evaluation}.
We use gpt-6.1-sol to assign two separate 0--10 scores: Authenticity assesses object structure, visual artifacts, and temporal coherence; Instruction Alignment assesses whether the specified objects, attributes, spatial relationships, and manipulations are correctly depicted.
We repeat the evaluation three times on the same generated videos and report the mean of the task-averaged scores across passes.
Table~\ref{tab:indomain_benchmark} shows that VIAL achieves the highest mean scores on both metrics, with 9.307 for Authenticity and 8.202 for Instruction Alignment.

\begin{table}[t]
\centering
\fontsize{8.5}{10}\selectfont
\setlength{\tabcolsep}{3pt}
\renewcommand{\arraystretch}{1.20}
\caption{In-domain evaluation on 75 laboratory tasks.
Scores are averaged across tasks and then across three evaluation passes on the same generated videos, on a 0--10 scale.
Higher scores are better.
Best and second-best means are bold and underlined, respectively.}
\label{tab:indomain_benchmark}
\begin{tabular*}{\columnwidth}{@{}l@{\extracolsep{\fill}}cc@{}}
\toprule
\textbf{Method} & Authenticity $\uparrow$ & Instruction Alignment $\uparrow$\\
\midrule
Base model & 5.976 & 5.920\\
SFT & 8.812 & 8.152\\
DPO & 9.183 & \underline{8.162}\\
cIPO~\cite{cipo} & 8.992 & 8.076\\
DenseDPO~\cite{densedpo} & 9.025 & 7.857\\
LocalDPO~\cite{localdpo} & \underline{9.188} & 7.811\\
\textbf{VIAL (Ours)} & \textbf{9.307} & \textbf{8.202}\\
\bottomrule
\end{tabular*}
\end{table}

\subsection{Analysis and Ablation Studies}
\label{sec:analysis}
\label{sec:mask_dilation_ablation}

Our comparisons assess the effectiveness of VIAL using a shared 5B backbone, and 5,909 preference pairs.
We expect larger models and more laboratory training data to further improve video quality and procedural correctness.

\begin{figure}[t]
\centering
\includegraphics[width=\columnwidth]{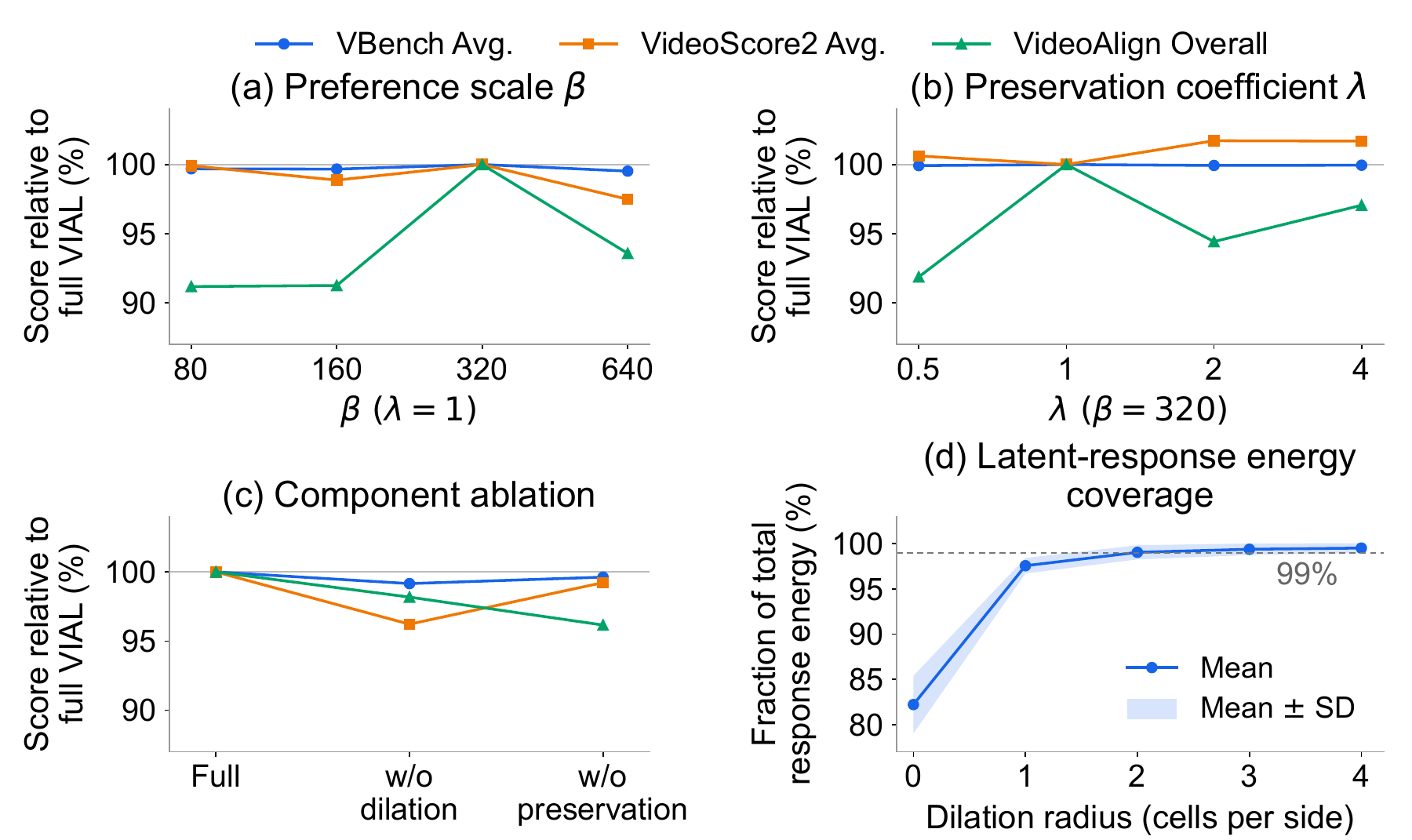}
\caption{\textbf{Ablation studies.}
(a) Preference scale $\beta$ and (b) preferred-sample preservation coefficient $\lambda$, with scores normalized to each metric's value at $\beta=320$ and $\lambda=1$, respectively.
(c) Full VIAL versus variants without spatial dilation or preferred-sample preservation, normalized to full VIAL.
All reference scores are set to 100\%.
(d) Coverage of squared latent changes after $16\times16$-pixel input perturbations.
The curve and shading show the mean $\pm$ SD across eight probes.
Two cells per side is the smallest tested dilation radius exceeding 99\% mean coverage (dashed line).}
\label{fig:vial_ablation}
\end{figure}

We ablate the preference scale $\beta\in\{80,160,320,640\}$ and the preferred-sample preservation coefficient $\lambda\in\{0.5,1,2,4\}$, holding the other parameter fixed at its default value.
The results are shown in Fig.~\ref{fig:vial_ablation}~(a, b), with each metric normalized to its score under our default setting of $\beta=320$ and $\lambda=1$.
We evaluate VideoAlign Overall (green), the average of five VBench dimensions (blue; background consistency, motion smoothness, subject consistency, temporal flickering, and overall semantic consistency), and the average of VideoScore2 Visual Quality, Text Alignment, and Physical/Common-sense Consistency (orange). Figure~\ref{fig:vial_ablation}(c) shows that removing either spatial dilation or preferred-sample preservation reduces performance, indicating that both components contribute to the effectiveness of VIAL.

Because the VAE encoder spreads local image information across neighboring latent positions, we spatially dilate the latent coverage map.
To choose the dilation radius, we perturb a $16\times16$-pixel region at two locations in each of four test inputs to the Wan2.2-TI2V-5B VAE.
We measure coverage as the sum of squared latent changes inside the dilated support divided by that across the entire latent representation.
Figure~\ref{fig:vial_ablation}(d) shows that two-cell dilation captures more than 99\% of this energy on average across eight probes, so we use a radius of two cells.

\section{Conclusion}
\label{sec:conclusion}

We presented VIAL, an event-guided preference optimization framework for laboratory video generation.
VIAL pairs real videos with rollback-based reconstructions and uses VLM annotations to focus preference optimization on spatiotemporal error regions.
Experiments demonstrate improvements in video quality, instruction alignment, and physical consistency, together with higher completion and overall scores on LabInstruct L1.
These results support the effectiveness of event-guided supervision for laboratory video generation.
Beyond laboratory settings, VIAL has the potential to generalize to fine-grained manipulation in household and logistics settings.
Remaining challenges include the cost of error-event annotation and extending VIAL to longer, multi-step procedures.

\pdfbookmark[1]{LLM Usage Statement}{llm}
\section*{LLM Usage Statement}

\noindent\textbf{Code assistance and author responsibility.}
Codex (OpenAI) assisted with developing and revising experimental code.
The authors reviewed the AI-assisted code and take responsibility for its correctness and use in the reported experiments.
Figures and tables were created by the authors.
The authors reviewed all AI-assisted materials, interpreted the experimental results, and determined the conclusions.
They take full responsibility for the accuracy, originality, and integrity of the work.

\medskip
\noindent\textbf{Generative models in the method.}
VIAL uses Wan2.2-TI2V-5B to generate rollback-based reconstructions that serve as candidate dispreferred samples.
We use gpt-6.1-sol to compare these reconstructions with their real-video counterparts and annotate error categories, spatial locations, and temporal intervals.
These annotations support pair selection and the construction of event-guided weight maps.

\medskip
\noindent\textbf{Generative models in evaluation.}
We use gpt-6.1-sol as an evaluator for both LabInstruct
and our in-domain benchmark.
The model assesses sampled frames from generated videos
using the evaluation prompts and task-specific checklists
or rubrics specified in the respective protocols.
Its structured judgments are converted into scores
using the corresponding scoring rules.

{
    \small
    \pdfbookmark[1]{References}{refs}
    \bibliographystyle{ieeenat_fullname}
    \bibliography{main}

@misc {labos,
	Title = {LabOS: The AI-XR Co-Scientist That Sees and Works With Humans},
	Author = {Cong, Le and Smerkous, David and Wang, Xiaotong and Yin, Di and Zhang, Zaixi and Jin, Ruofan and Wang, Yinkai and Gerasimiuk, Michal and Dinesh, Ravi and Smerkous, Alex and Shi, Lihan and Zheng, Zhaoyi and Lam, Ian and Wu, Xuekun and Liu, Shilong and Li, Peishan and Zhu, Yi and Zhao, Ning and Parakh, Meenal and Serrao, Simran and Mohammad, Imran and Chen, Chao-Yeh and Xie, Xiufeng and Chen, Tiffany and Weinstein, David and Barbone, Greg and Caglar, Belgin and Sunwoo, John and Li, Fuxin and Deng, Jia and Wu, Joseph and Wu, Sanfeng and Wang, Mengdi},
	DOI = {10.21203/rs.3.rs-8154250/v1},
	Publisher = {Research Square},
	Year = {2025},
	URL = {https://doi.org/10.21203/rs.3.rs-8154250/v1},
}

@article{autolab,
  title={Autonomous chemical research with large language models},
  author={Boiko, Daniil A and MacKnight, Robert and Kline, Ben and Gomes, Gabe},
  journal={Nature},
  volume={624},
  number={7992},
  pages={570--578},
  year={2023},
  publisher={Nature Publishing Group UK, London}
}

@article{cipo,
  title={Temporal Concentration from Rollout Errors: Implicit Preference Optimization for Text-to-Video Diffusion},
  author={Liu, Henglin and Kong, Fangyuan and Wang, Jing and Lin, Yizhou and Huang, Nisha and Liu, Chang and Wang, Xintao and Wan, Pengfei and Gai, Kun and Li, Xiu},
  journal={arXiv preprint arXiv:2607.28058},
  year={2026}
}

@inproceedings{cogvideox,
  title={Cogvideox: Text-to-video diffusion models with an expert transformer},
  author={Yang, Zhuoyi and Teng, Jiayan and Zheng, Wendi and Ding, Ming and Huang, Shiyu and Xu, Jiazheng and Yang, Yuanming and Hong, Wenyi and Zhang, Xiaohan and Feng, Guanyu and others},
  booktitle={International Conference on Learning Representations},
  volume={2025},
  pages={83048--83077},
  year={2025}
}

@article{densedpo,
  title={Densedpo: Fine-grained temporal preference optimization for video diffusion models},
  author={Wu, Ziyi and Kag, Anil and Skorokhodov, Ivan and Menapace, Willi and Mirzaei, Ashkan and Gilitschenski, Igor and Tulyakov, Sergey and Siarohin, Aliaksandr},
  journal={Advances in Neural Information Processing Systems},
  volume={38},
  pages={171632--171668},
  year={2026}
}

@inproceedings{diffusiondpo,
  title={Diffusion model alignment using direct preference optimization},
  author={Wallace, Bram and Dang, Meihua and Rafailov, Rafael and Zhou, Linqi and Lou, Aaron and Purushwalkam, Senthil and Ermon, Stefano and Xiong, Caiming and Joty, Shafiq and Naik, Nikhil},
  booktitle={2024 IEEE/CVF Conference on Computer Vision and Pattern Recognition (CVPR)},
  pages={8228--8238},
  year={2024},
  organization={IEEE}
}

@article{dpo,
  title={Direct preference optimization: Your language model is secretly a reward model},
  author={Rafailov, Rafael and Sharma, Archit and Mitchell, Eric and Manning, Christopher D and Ermon, Stefano and Finn, Chelsea},
  journal={Advances in neural information processing systems},
  volume={36},
  pages={53728--53741},
  year={2023}
}

@inproceedings{dreamvideo,
  title={Dream video: Composing your dream videos with customized subject and motion},
  author={Wei, Yujie and Zhang, Shiwei and Qing, Zhiwu and Yuan, Hangjie and Liu, Zhiheng and Liu, Yu and Zhang, Yingya and Zhou, Jingren and Shan, Hongming},
  booktitle={2024 IEEE/CVF Conference on Computer Vision and Pattern Recognition (CVPR)},
  pages={6537--6549},
  year={2024},
  organization={IEEE}
}

@inproceedings{egoexolearn,
  title={Egoexolearn: A dataset for bridging asynchronous ego-and exo-centric view of procedural activities in real world},
  author={Huang, Yifei and Chen, Guo and Xu, Jilan and Zhang, Mingfang and Yang, Lijin and Pei, Baoqi and Zhang, Hongjie and Dong, Lu and Wang, Yali and Wang, Limin and others},
  booktitle={2024 IEEE/CVF Conference on Computer Vision and Pattern Recognition (CVPR)},
  pages={22072--22086},
  year={2024},
  organization={IEEE}
}

@inproceedings{expvid,
  title={ExpVid: a benchmark for experiment video understanding \& reasoning},
  author={Xu, Yicheng and Wu, Yue and Yu, Jiashuo and Yan, Ziang and Jiang, Tianxiang and He, Yinan and Zhao, Qingsong and Chen, Kai and Qiao, Yu and Wang, Limin and others},
  booktitle={International Conference on Learning Representations},
  volume={2026},
  pages={83310--83348},
  year={2026}
}

@article{finebio,
  title={Finebio: A fine-grained video dataset of biological experiments with hierarchical annotation},
  author={Yagi, Takuma and Ohashi, Misaki and Huang, Yifei and Furuta, Ryosuke and Adachi, Shungo and Mitsuyama, Toutai and Sato, Yoichi},
  journal={International Journal of Computer Vision},
  volume={133},
  number={10},
  pages={7352--7367},
  year={2025},
  publisher={Springer}
}

@article{flowdpo,
  title={Improving video generation with human feedback},
  author={Liu, Jie and Liu, Gongye and Liang, Jiajun and Yuan, Ziyang and Liu, Xiaokun and Zheng, Mingwu and Wu, Xiele and Wang, Qiulin and Xia, Menghan and Wang, Xintao and others},
  journal={Advances in Neural Information Processing Systems},
  volume={38},
  pages={82155--82192},
  year={2026}
}

@inproceedings{
flowmatching,
title={Flow Matching for Generative Modeling},
author={Yaron Lipman and Ricky T. Q. Chen and Heli Ben-Hamu and Maximilian Nickel and Matthew Le},
booktitle={The Eleventh International Conference on Learning Representations },
year={2023},
url={https://openreview.net/forum?id=PqvMRDCJT9t}
}

@inproceedings{instructvideo,
  title={Instructvideo: Instructing video diffusion models with human feedback},
  author={Yuan, Hangjie and Zhang, Shiwei and Wang, Xiang and Wei, Yujie and Feng, Tao and Pan, Yining and Zhang, Yingya and Liu, Ziwei and Albanie, Samuel and Ni, Dong},
  booktitle={2024 IEEE/CVF Conference on Computer Vision and Pattern Recognition (CVPR)},
  pages={6463--6474},
  year={2024},
  organization={IEEE}
}

@article{internw0,
  title={InternW0: A Foundational Physical World Model for Efficient Real-World Interactions},
  author={Cai, Jisong and Mu, Yao and Yang, Ganlin and Cao, Zhe and Tu, Zhangzheng and Gao, Xing and Li, Kailin and Zhan, Xinyu and Yang, Lixin and Zhu, Yangkun and others},
  journal={arXiv preprint arXiv:2609.27656},
  year={2026}
}

@article{labinstruct,
  title={LabInstruct: Benchmarking Situated Instructional Video Generation for Lab Procedures},
  author={Fu, Yuming and Wu, Weijia and Chen, Jing and Tang, Jiahao and Chen, Feifei and Zhu, Hongyu and Jin, Xin and Wang, Alex Jinpeng},
  journal={arXiv preprint arXiv:2610.14020},
  year={2026}
}

@InProceedings{localdpo,
    author    = {Huang, Zitong and Zhang, Kaidong and Ding, Yukang and Gao, Chao and Ding, Rui and Chen, Ying and Zuo, Wangmeng},
    title     = {Mind the Generative Details: Direct Localized Detail Preference Optimization for Video Diffusion Models},
    booktitle = {Proceedings of the IEEE/CVF Conference on Computer Vision and Pattern Recognition (CVPR)},
    month     = {June},
    year      = {2026},
    pages     = {35998-36008}
}

@inproceedings{onlinevpo,
  title={Align Video Diffusion Model with Online Video-Centric Preference Optimization},
  author={Zhang, Jiacheng and Wu, Jie and Chen, Weifeng and Ji, Yatai and Xiao, Xuefeng and Huang, Weilin and Han, Kai},
  booktitle={2026 IEEE/CVF Winter Conference on Applications of Computer Vision (WACV)},
  pages={6142--6152},
  year={2026},
  organization={IEEE}
}

@inproceedings{phantom,
  title={Phantom: Subject-consistent video generation via cross-modal alignment},
  author={Liu, Lijie and Ma, Tianxiang and Li, Bingchuan and Chen, Zhuowei and Liu, Jiawei and Li, Gen and Zhou, Siyu and He, Qian and Wu, Xinglong},
  booktitle={2025 IEEE/CVF International Conference on Computer Vision (ICCV)},
  pages={14951--14961},
  year={2025},
  organization={IEEE}
}

@InProceedings{phyco,
    author    = {Narayanan, Sriram and Jiang, Ziyu and Narasimhan, Srinivasa and Chandraker, Manmohan},
    title     = {PhyCo: Learning Controllable Physical Priors for Generative Motion},
    booktitle = {Proceedings of the IEEE/CVF Conference on Computer Vision and Pattern Recognition (CVPR)},
    month     = {June},
    year      = {2026},
    pages     = {41892-41902}
}

@InProceedings{phygenbench,
  title = 	 {Towards World Simulator: Crafting Physical Commonsense-Based Benchmark for Video Generation},
  author =       {Meng, Fanqing and Liao, Jiaqi and Tan, Xinyu and Lu, Quanfeng and Shao, Wenqi and Zhang, Kaipeng and Cheng, Yu and Li, Dianqi and Luo, Ping},
  booktitle = 	 {Proceedings of the 42nd International Conference on Machine Learning},
  pages = 	 {43781--43806},
  year = 	 {2025},
  editor = 	 {Singh, Aarti and Fazel, Maryam and Hsu, Daniel and Lacoste-Julien, Simon and Berkenkamp, Felix and Maharaj, Tegan and Wagstaff, Kiri and Zhu, Jerry},
  volume = 	 {267},
  series = 	 {Proceedings of Machine Learning Research},
  month = 	 {13--19 Jul},
  publisher =    {PMLR},
  url = 	 {https://proceedings.mlr.press/v267/meng25c.html},
}

@inproceedings{physgen,
  title={Physgen: Rigid-body physics-grounded image-to-video generation},
  author={Liu, Shaowei and Ren, Zhongzheng and Gupta, Saurabh and Wang, Shenlong},
  booktitle={European Conference on Computer Vision},
  pages={360--378},
  year={2024},
  organization={Springer}
}

@InProceedings{phyt2v,
    author    = {Xue, Qiyao and Yin, Xiangyu and Yang, Boyuan and Gao, Wei},
    title     = {PhyT2V: LLM-Guided Iterative Self-Refinement for Physics-Grounded Text-to-Video Generation},
    booktitle = {Proceedings of the IEEE/CVF Conference on Computer Vision and Pattern Recognition (CVPR)},
    month     = {June},
    year      = {2025},
    pages     = {18826-18836}
}

@misc{realdpo,
      title={RealDPO: Real or Not Real, that is the Preference}, 
      author={Guo Cheng and Danni Yang and Ziqi Huang and Jianlou Si and Chenyang Si and Ziwei Liu},
      year={2025},
      eprint={2510.14955},
      archivePrefix={arXiv},
      primaryClass={cs.CV},
      url={https://arxiv.org/abs/2510.14955}, 
}

@article{roboculture,
  title={RoboCulture enables modular robotic plate-based cell automation},
  author={Angers, Kevin and Darvish, Kourosh and Yoshikawa, Naruki and Okhovatian, Sargol and Bannerman, Dawn and Yakavets, Ilya and Shkurti, Florian and Aspuru-Guzik, Al{\'a}n and Radisic, Milica},
  journal={Cell Reports Physical Science},
  volume={7},
  number={7},
  year={2026},
  publisher={Elsevier}
}

@article{smaug,
  title={Smaug: Fixing failure modes of preference optimisation with dpo-positive},
  author={Pal, Arka and Karkhanis, Deep and Dooley, Samuel and Roberts, Manley and Naidu, Siddartha and White, Colin},
  journal={arXiv preprint arXiv:2402.13228},
  year={2024}
}

@inproceedings{streamingt2v,
  title={Streamingt2v: Consistent, dynamic, and extendable long video generation from text},
  author={Henschel, Roberto and Khachatryan, Levon and Poghosyan, Hayk and Hayrapetyan, Daniil and Tadevosyan, Vahram and Wang, Zhangyang and Navasardyan, Shant and Shi, Humphrey},
  booktitle={2025 IEEE/CVF Conference on Computer Vision and Pattern Recognition (CVPR)},
  pages={2568--2577},
  year={2025},
  organization={IEEE}
}

@inproceedings{
unisim,
title={Learning Interactive Real-World Simulators},
author={Sherry Yang and Yilun Du and Seyed Kamyar Seyed Ghasemipour and Jonathan Tompson and Dale Schuurmans and Pieter Abbeel},
booktitle={NeurIPS 2023 Workshop on Generalization in Planning},
year={2023},
url={https://openreview.net/forum?id=tz5Qga2tNJ}
}

@inproceedings{vbench,
  title={Vbench: Comprehensive benchmark suite for video generative models},
  author={Huang, Ziqi and He, Yinan and Yu, Jiashuo and Zhang, Fan and Si, Chenyang and Jiang, Yuming and Zhang, Yuanhan and Wu, Tianxing and Jin, Qingyang and Chanpaisit, Nattapol and others},
  booktitle={2024 IEEE/CVF Conference on Computer Vision and Pattern Recognition (CVPR)},
  pages={21807--21818},
  year={2024},
  organization={IEEE}
}

@inproceedings{videophy2,
  title={Videophy-2: A challenging action-centric physical commonsense evaluation in video generation},
  author={Bansal, Hritik and Peng, Clark and Bitton, Yonatan and Goldenberg, Roman and Grover, Aditya and Chang, Kai-Wei},
  booktitle={International Conference on Learning Representations},
  volume={2026},
  pages={118456--118470},
  year={2026}
}

@article{wan,
  title={Wan: Open and advanced large-scale video generative models},
  author={Wan, Team and Wang, Ang and Ai, Baole and Wen, Bin and Mao, Chaojie and Xie, Chen-Wei and Chen, Di and Yu, Feiwu and Zhao, Haiming and Yang, Jianxiao and others},
  journal={arXiv preprint arXiv:2503.20314},
  year={2025}
}

@article{videoscore2,
  title={Videoscore2: Think before you score in generative video evaluation},
  author={He, Xuan and Jiang, Dongfu and Nie, Ping and Liu, Minghao and Jiang, Zhengxuan and Su, Mingyi and Ma, Wentao and Lin, Junru and Ye, Chun and Lu, Yi and others},
  journal={arXiv preprint arXiv:2509.22799},
  year={2025}
}
}

\clearpage
\pdfbookmark[0]{Supplementary Material}{supplement}
\maketitlesupplementary

\appendix
\setcounter{table}{0}
\setcounter{figure}{0}
\renewcommand{\thetable}{S\arabic{table}}
\renewcommand{\thefigure}{S\arabic{figure}}
\renewcommand{\theHtable}{supp.\arabic{table}}
\renewcommand{\theHfigure}{supp.\arabic{figure}}
\newcounter{suppprompt}
\renewcommand{\thesuppprompt}{S\arabic{suppprompt}}
\lstdefinestyle{suppprompt}{style=annotationinput,basicstyle=\ttfamily\fontsize{6}{6.9}\selectfont,aboveskip=3pt,belowskip=3pt}

\section{Data Preparation and Training}
\label{sec:supp_training}

\subsection{SFT Data and Clip Construction}
We use supervised fine-tuning (SFT) on real laboratory demonstrations to adapt the pretrained flow-based video generator to the laboratory domain.
The SFT dataset combines 6.424 hours of FineBio videos and 5.150 hours of EgoExoLearn videos, totaling 11.57 hours across the training, validation, and test splits.
The training split contains 18,907 clips.
The validation and test splits each contain 1,188 clips.
Each clip is paired with its corresponding instruction, with the first frame after preprocessing serving as the conditioning image.

FineBio explicitly defines atomic-operation clips through annotated start and end times, which we use to extract the corresponding clips.
We construct instructions from the action and object labels provided by the dataset.
For example, the dataset label ``insert-blue\_pipette-blue\_tip'' specifies the action ``insert'', the manipulated object ``blue\_pipette'', and the target object ``blue\_tip''.
The instruction used for training is ``First-person laboratory video. A person inserts the blue pipette into the blue tip.''

EgoExoLearn provides descriptions and temporal boundaries for annotated activities.
We extract egocentric laboratory clips using these boundaries and retain clips with accompanying descriptions and durations of at most eight seconds.
Each dataset-provided description serves directly as the corresponding instruction.
For example, the description ``Put the small test tube on the table.'' is used unchanged as the training instruction.

\subsection{Video Preprocessing}
\label{sec:supp_video_preprocessing}
We preprocess clips from FineBio and EgoExoLearn into $512\times384$-pixel inputs for our Wan2.2-TI2V-5B backbone, using the video preprocessing $\mathcal P$ introduced in the main text.

The FineBio and EgoExoLearn source videos used in our experiments have frame sizes of $1920\times1440$ and $1088\times1080$ pixels, respectively.
We resize frames from both datasets to a width of 512 pixels while preserving their aspect ratios.
FineBio frames then measure $512\times384$ pixels and require no further cropping; EgoExoLearn frames are center-cropped vertically to a height of 384 pixels.
The same resizing and cropping are applied to every frame within a clip.

\subsection{Supervised Fine-Tuning}
Starting from the pretrained Wan2.2-TI2V-5B checkpoint, we adapt the flow-based video generator to laboratory videos through full-parameter fine-tuning on the SFT training split.
We train for 20 epochs using AdamW with a constant learning rate of $10^{-6}$, a global batch size of 16, and weight decay 0.01.
We maintain an exponential moving average (EMA) of the flow-based video generator parameters with decay 0.9999.
The resulting SFT checkpoint is used for rollback-based reconstruction and initializes both the trainable flow-based video generator and frozen reference for preference training.
Training takes approximately 160 hours on four NVIDIA A100 80GB GPUs, totaling approximately 640 GPU-hours.

\subsection{Rollback-based Candidate Construction}
Using the frozen SFT flow-based video generator obtained above, we construct candidate preference pairs from the SFT training, validation, and test splits.
For each real preferred video $x^+$, we apply $\mathcal P$ as described in Sec.~\ref{sec:supp_video_preprocessing} and encode it as $\tilde z^+=\mathcal E(\mathcal P(x^+))$.
The corresponding candidate dispreferred sample is obtained through rollback-based reconstruction.

We use the standard Wan2.2-TI2V-5B sampling configuration with a 50-step inference schedule.
We add Gaussian noise to $\tilde z^+$ at $s_{10}$, which is the noise level after 10 denoising steps starting from pure noise:
\begin{equation}
\mathcal R_{s_{10}}(\tilde z^+,\epsilon_{\rm r})
=(1-s_{10})\tilde z^++s_{10}\epsilon_{\rm r}.
\end{equation}
Conditioned on the initial frame and instruction $c=(f_0,p)$, the frozen SFT flow-based video generator performs the remaining 40 denoising updates.
We decode the reconstructed latent and save the resulting video as the candidate dispreferred sample.

\begin{figure*}[t]
\centering
\includegraphics[width=\textwidth]{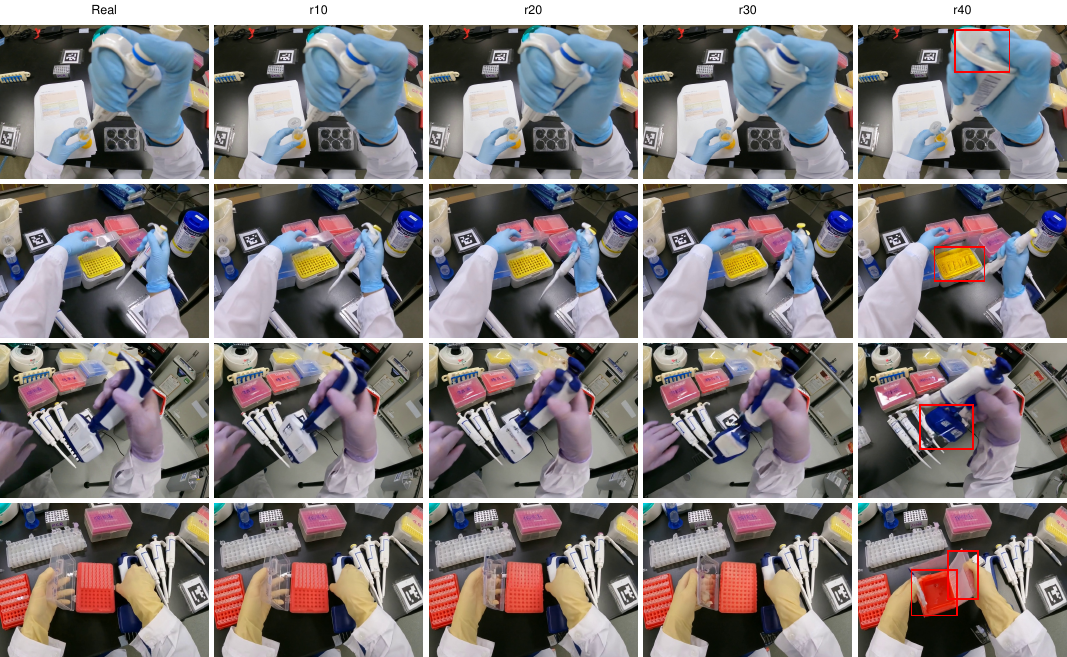}
\caption{Rollback-depth comparison on four clips.
Columns show the real reference and reconstructions with 10, 20, 30, and 40 denoising updates, using the same SFT model and sampled Gaussian noise for each clip.
From top to bottom, the tasks are inserting a pipette into a 50-mL tube, opening a tip box with a yellow interior, picking up an eight-channel pipette, and opening a tip box with a red interior.
Reconstructions with fewer updates largely preserve object structures.
Red boxes highlight errors after 40 updates: pipette-body deformation, distorted tip-rack holes, multichannel-pipette deformation, and missing tips with a deformed box lid, respectively.}
\label{fig:supp_rollback_depth}
\end{figure*}

Figure~\ref{fig:supp_rollback_depth} compares reconstructions obtained with 10, 20, 30, and 40 denoising updates, using the same SFT model and sampled Gaussian noise across rollback depths for each source clip.
In these examples, reconstructions with 10, 20, and 30 updates largely preserve object structures, while 40 updates introduce visible errors, including pipette deformation and missing or distorted tip-box structures, as highlighted by the red boxes.
We therefore use 40 denoising updates to construct candidate dispreferred samples.
Following the automatic error-event annotation and pair-selection procedure in Sec.~\ref{sec:supp_annotation_protocol}, we retain 5,909 training pairs, 530 validation pairs, and 516 test pairs.

\subsection{Preference Optimization}

\par\addvspace{4pt}\noindent\phantomsection\textbf{Event-Guided Preference Optimization.}\ 
We use the retained preference pairs to optimize the SFT-initialized flow-based video generator.
Both videos in each pair are re-encoded for preference training as $z^\pm=\mathcal E(\mathcal P(x^\pm))$, where $z^\pm$ denote training latents.
The error-event annotations undergo the same spatial transformation as the videos before the event-guided weight map is constructed as described in Sec.~\ref{sec:supp_event_optimization}.
The preferred and dispreferred samples share the initial-frame condition, sampled noise, noise level, and event-guided weight map.

The trainable flow-based video generator and frozen reference are initialized from the same SFT checkpoint.
VIAL uses full-parameter fine-tuning for 10 epochs with a learning rate of $10^{-7}$, a global batch size of 16, $\beta=320$, and $\lambda=1$.
The reference flow-based video generator and VAE remain frozen.
Training for 10 epochs takes approximately 21 hours on four NVIDIA A800 GPUs, totaling approximately 84 GPU-hours.

\par\addvspace{4pt}\noindent\textbf{Compared methods.}\ 
\label{sec:supp_comparison_settings}
We compare with the pretrained base model, SFT, DPO~\cite{dpo}, cIPO~\cite{cipo}, DenseDPO~\cite{densedpo}, and LocalDPO~\cite{localdpo}.
The base model uses the original Wan2.2-TI2V-5B weights, and SFT uses the checkpoint described above.
DPO and cIPO use full-parameter fine-tuning.
DenseDPO uses low-rank adaptation (LoRA) with rank and $\alpha$ both set to 128, while LocalDPO uses rank 64 and $\alpha=128$.
All preference-based baselines use the same 5,909 training pairs, with objectives and training configurations following their respective protocols.
The VAE remains frozen for all methods.
We select the checkpoint for each preference-based baseline using validation loss.
Table~\ref{tab:supp_preference_configs} summarizes the training configurations.

\begin{table*}[t]
\centering\footnotesize
\setlength{\tabcolsep}{2.5pt}
\renewcommand{\arraystretch}{1.15}
\caption{Training configurations for VIAL and the preference baselines.}
\label{tab:supp_preference_configs}
\begin{tabularx}{\textwidth}{@{}ll*{8}{>{\centering\arraybackslash}X}@{}}\toprule
Method & \shortstack[l]{Training\\mode} & \shortstack{LoRA rank\\/ $\alpha$} & \shortstack{Learning\\rate} & $\beta$ & \shortstack{Global\\batch size} & Epochs & \shortstack{Weight\\decay} & \shortstack{Warmup\\steps} & \shortstack{Gradient\\clipping}\\\midrule
DPO~\cite{dpo} & Full fine-tuning & --- & $10^{-7}$ & 320 & 16 & 10 & 0.01 & 50 & 0.5\\
cIPO~\cite{cipo} & Full fine-tuning & --- & $10^{-7}$ & 20 & 16 & 10 & 0.01 & 50 & 0.5\\
DenseDPO~\cite{densedpo} & LoRA & 128 / 128 & $10^{-5}$ & 500 & 256 & 10 & 0.01 & 250 & 1.0\\
LocalDPO~\cite{localdpo} & LoRA & 64 / 128 & $10^{-5}$ & 5000 & 128 & 10 & 0.001 & 10 & 1.0\\
\rowcolor{oursrowgray} VIAL & Full fine-tuning & --- & $10^{-7}$ & 320 & 16 & 10 & 0.01 & 50 & 0.5\\
\bottomrule
\end{tabularx}
\end{table*}

\section{Annotation Protocol, Pair Selection, and Event-Error Types}
\label{sec:supp_annotation_protocol}\label{sec:supp_error_catalog}\label{sec:supp_annotation_cost}

\begin{figure*}[t]
\centering
\includegraphics[width=\textwidth]{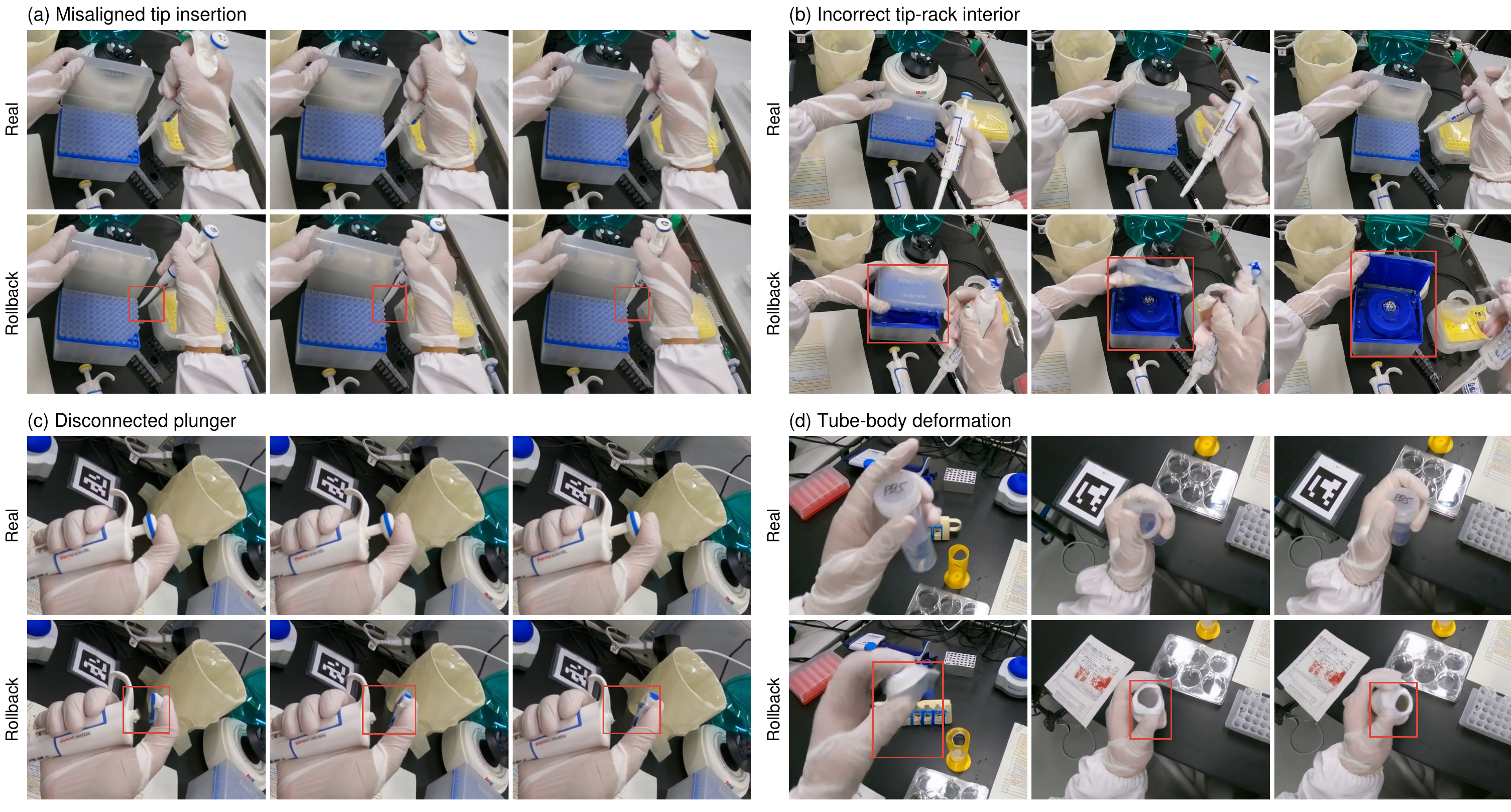}
\caption{Four real--rollback video pairs with automatic error localization: (a) misaligned tip insertion, (b) incorrect tip-rack interior, (c) disconnected plunger, and (d) tube-body deformation. Real references are shown above their rollback reconstructions. For visualization, the error regions are cropped and enlarged after annotation, using identical crop coordinates and scaling for each corresponding real--rollback frame pair. Red boxes show the original automatic annotations transformed with the crop; they were not re-annotated on the enlarged images.}
\label{fig:supp_automatic_annotation}
\end{figure*}

We use gpt-6.1-sol to compare each rollback-based reconstruction with its real preferred counterpart and output structured error-event annotations, including event-error types, temporal intervals, bounding boxes, and comparative evidence from the paired videos.
The inputs comprise the paired video frames, the generation instruction, and an annotation prompt with reference descriptions of 21 error categories.
The model compares the paired videos frame by frame to identify and localize error events.
The annotations are returned in JSON format. Bounding boxes are recorded as $(x_1,y_1,x_2,y_2)$, with horizontal and vertical coordinates normalized by the dispreferred frame's width and height, respectively, and scaled to $0$--$1000$.
Prompt~\ref{prompt:supp_annotation} provides the annotation prompt and reference descriptions of 21 error categories to guide error identification.
Identified errors may match the provided examples or belong to other types; each is assigned a specific event-error type.

After annotation, we retain candidate pairs with at least one clear error in the dispreferred video relative to its preferred counterpart and nonzero total weight after mapping, following Sec.~\ref{sec:regional_dpo}.
This yields 6,955 pairs: 5,909 for training, 530 for validation, and 516 for testing.
The retained pairs cover 84 event-error types grouped into eight major categories, as summarized in Table~\ref{tab:supp_error_taxonomy}.
Figure~\ref{fig:supp_automatic_annotation} shows examples of the retained pairs and their automatically annotated error regions.
The API cost of annotation is US\$844.24.

\begin{figure*}[tp]
\centering
\begin{minipage}{\textwidth}
\refstepcounter{suppprompt}
\label{prompt:supp_annotation}
\caption*{Prompt~\thesuppprompt. Annotation prompt and reference descriptions of 21 error categories.}
\begin{lstlisting}[style=suppprompt]
Compare the supplied preferred and dispreferred video frames frame by frame. Use the 21 error examples as guidance and also identify other clear errors, assigning each an error_type that names the specific error. Do not mistake normal perspective effects, occlusions, the multiple channels of a multichannel pipette, or valid tool changes for errors. Do not treat differences in action stages as errors. Rely only on visual evidence; do not force observations to match the error examples.

Return a JSON object with status and detections. Set status to "clear_errors", "no_clear_error", or "uncertain". If no clear error is found or the judgment is uncertain, return an empty detections array. For clear errors, use the structure below, replacing the example text, frame indices, and coordinates with the actual annotations:
{
  "status": "clear_errors",
  "detections": [
    {
      "error_type": "Specific event-error type",
      "preferred_observation": "Visual evidence from the preferred video",
      "dispreferred_observation": "Visual evidence from the dispreferred video",
      "evidence_frames": [1, 2],
      "first_frame": 1,
      "last_frame": 2,
      "bboxes": [
        {"frame": 1, "xyxy_norm_1000": [100, 100, 200, 200]},
        {"frame": 2, "xyxy_norm_1000": [150, 150, 250, 250]}
      ]
    }
  ]
}

All frame indices refer to the supplied dispreferred video frames. Normalize coordinates to the dispreferred image on a scale of 0-1000. For a missing object, place the bounding box where it should be.
\end{lstlisting}
\smallskip\noindent
\begin{minipage}[t]{0.485\textwidth}
\begin{lstlisting}[style=suppprompt]
E01. Bent or branching pipette
The lower part or the entire pipette is bent, forked, has extra branches, or has an implausible structure relative to the preferred sample.
E02. Duplicate remains after pickup
After the hand picks up an object, a duplicate remains at its original position. Check the preferred sample to confirm that the object should no longer be there.
E03. Pipette misaligned with or not inserted into a tip opening
The lower end of the pipette does not enter a tip-rack opening, is not aligned with it, or is inserted at an incorrect location such as the box lid.
E04. Incorrect pipette plunger or thumb motion
The thumb-operated plunger at the top of the pipette detaches from the body or becomes distorted; the thumb fails to perform a reasonable press/release motion, remains stationary, or makes an implausible number of presses.
E05. Tip disposal misses the waste container
During pipette-tip disposal, the pipette points toward another area rather than the pale ochre waste container, or the lower end of the pipette is incorrectly rendered, preventing a plausible disposal action.
E06. Severe errors in the tip-box interior or transparent lid
After a blue, yellow, or red tip box is opened, its interior loses the regular side-by-side arrangement of transparent tips; the transparent lid disappears, separates abnormally from the body, or has an obviously incorrect structure.
E07. Loss of the transparent pipette-tip structure
The tip at the lower end of the pipette disappears relative to the preferred sample, or changes from a transparent structure into a clearly opaque, solid, or unrecognizable structure.
E08. Overall deformation of a transparent six-well plate
The transparent six-well plate becomes distorted, bent, or loses its rigid rectangular plate structure.
E09. Test tube appears in an implausible region
A test tube or tube-shaped object appears without a visible source in a region where it is absent in the preferred sample.
E10. Rack or duplicate error when picking up a 50 mL tube
When a 50 mL tube is picked up, its blue single-tube holder is lifted together with it, or a duplicate tube remains in the holder after pickup.
E11. Requested operation not performed or incorrect object state
The instructed operation is not performed; for example, a 50 mL tube cap is not opened when requested, the cap is incorrectly rendered, or the tube body loses its structure after opening.
\end{lstlisting}
\end{minipage}\hfill
\begin{minipage}[t]{0.485\textwidth}
\begin{lstlisting}[style=suppprompt]
E12. Plate base disappears after lifting the lid
When the lid of a six-well plate is lifted in preparation for pipetting, the lower plate base disappears. When the underlying object is present, the transparent lid region should not reveal only the black workbench.
E13. Loss of structure of a small tube held in the hand
After a small tube is held in the hand, its transparent cylindrical structure is no longer clearly recognizable, appearing melted, distorted, or absent.
E14. Lid distortion or hand penetration while closing a microcentrifuge
When the lid of a blue microcentrifuge is closed, the rigid spherical lid becomes distorted or deformed, or the hand sinks into or passes through the lid.
E15. Six-well plate changes to four wells
A plate that should have six wells has only four recognizable wells on the table, or its well count decreases relative to the preferred sample.
E16. Indistinct centrifuge tube in the black holder
When a centrifuge tube is taken from the black holder inside the blue microcentrifuge, the tube structure disappears, becomes blurred, or cannot be distinguished from the holder.
E17. Pipette appearance changes or deforms nonphysically during pickup or placement
The pipette changes shape, style, or identity after being picked up from or returned to the table; during motion it undergoes distortion that cannot be explained by normal perspective.
E18. Extra rod-like structure on a 50 mL object
An implausible rod-like structure appears on the 50 mL object in the dispreferred sample but is absent from the preferred sample.
E19. Incorrect pipette-tube interaction or tube position relative to its rack
During insertion, the tube becomes distorted, the pipette tip fails to enter the tube, or a tube that should be in the rack according to the interaction in the preferred sample appears outside it; exclude normal pickup and occlusion.
E20. Held instrument changes category
An instrument changes category after being held, for example a large tube becomes a small tube; exclude perspective foreshortening, normal tool changes, and occlusion.
E21. Instrument appears in the hand without cause
An extra instrument inconsistent with the operation appears in the hand, such as a pipette appearing from nowhere; compare against the preferred sample and exclude normal pickup.
\end{lstlisting}
\end{minipage}
\end{minipage}
\end{figure*}

\begin{table*}[t]\centering\fontsize{7.5}{9}\selectfont
\setlength{\tabcolsep}{3pt}
\caption{Complete inventory of 84 fine-grained event-error types grouped into eight major categories. The Types and Pairs columns report the number of event-error types and retained pairs in each category, respectively, with 6,955 pairs across all splits.}
\label{tab:supp_error_taxonomy}
\begin{tabularx}{\textwidth}{@{}p{0.13\textwidth}Xrr@{}}\toprule
Major category & Fine-grained event-error types & Types & Pairs\\\midrule
Interaction & Pickup unintentionally lifts a rack, rotor, or holder; Pipette misses a tip-box opening; Tip ejection misses the waste container or lacks a visible endpoint; Pipette or tube component fails to enter or connect to a tube; Tube misaligned with its support or target; Tube or component assumes an unsupported pose or floats; Instrument remains suspended after release; Detached lid floats & 8 & 229\\
Geometry & Waste-container shape deforms; Mixer shape deforms; Pen shape deforms; Background chair or cable deforms; Other container or instrument deforms; Unspecified object deforms; Malformed fingers, hand, or limb; Pipette breaks, forks, or develops branches; Pipette body bends, twists, or changes proportions & 9 & 1095\\
Action & Thumb does not contact or press the plunger; Plunger fails to return after pressing; Incorrect lid opening or unscrewing; Incorrect lid closure; Incomplete placement or release; Incomplete tip ejection; Other specified operation left incomplete; Wrong object picked up & 8 & 280\\
Addition / duplication & Duplicate remains after pickup; Instrument appears in the hand without a source; Tube appears without a source; Spurious rod attached to a tube or pipette; Pipette duplicated or added on the bench; Spurious components attached to instruments or containers; Other object appears without a source & 7 & 637\\
Disappearance & Plate base disappears; Culture plate disappears; Plate lid disappears; Waste container disappears; Mixer disappears; Pen disappears; Tissue or packaging disappears; Background person disappears or merges with the scene; Other container or instrument disappears; Unspecified object disappears; Pipette or major component disappears; Tube rack or support disappears; Tube disappears from its support; Tip-box lid disappears; Tip box disappears & 15 & 290\\
Structure & Incorrect culture-plate well count; Incorrect plate-lid circular-feature count; Malformed plate wells or rims; Malformed plate-lid wells or rims; Abnormal plate shape or material; Abnormal plate-lid shape or material; Disrupted centrifuge rotor or holder holes; Centrifuge lid deforms, changes material, or disappears; Centrifuge tubes disappear or lose structure; Abnormal centrifuge body or base; Plunger or button deforms; Plunger or button disconnects from the body; Plunger or button is missing; Multichannel tip array is missing, fused, or has the wrong count; Malformed conical or tubular tip structure; Disrupted tube-rack holes or frame; Tube body deforms or loses structure; Disrupted strip-tube array or transparent tube bodies; Disrupted strip caps or individual caps; Abnormal tube-cap shape, attachment, or presence; Disrupted tip-box insert or tip array; Abnormal tip-box lid shape, material, or attachment; Abnormal tip-box shape or identity & 23 & 3293\\
Visual artifacts & Altered markers, text, or grid patterns; Persistent ghosting or trailing & 2 & 116\\
Identity / material & Waste-container identity or material changes; Mixer identity or material changes; Pen identity or material changes; Tissue or packaging changes identity or material; Background chair or cable changes identity or material; Other container or instrument changes identity or material; Unspecified object changes identity or material; Pipette tip loses transparency; Pipette category or channel type changes; Inconsistent pipette appearance or body structure; Tube loses transparent material or cylindrical structure; Tip-box color or identity changes & 12 & 1015\\
\midrule Total & --- & 84 & 6,955\\
\bottomrule\end{tabularx}\end{table*}

\section{Event-Guided Weight Map Construction}
\label{sec:supp_event_optimization}

\subsection{Mapping Error-Event Annotations to Latent Space}
\label{sec:supp_mask_mapping}

We convert the error-event annotations obtained in Sec.~\ref{sec:supp_annotation_protocol} into the event-guided weight map $W$ used for preference optimization.
The mapping follows Sec.~\ref{sec:regional_dpo} and Fig.~\ref{fig:event_latent_mapping}.

\par\addvspace{4pt}\noindent\phantomsection\textbf{Coordinate Conversion and Video-Space Event Masks.}\ 
Both the preferred and rollback-based dispreferred videos are already preprocessed to $512\times384$ pixels before annotation.
The annotated boxes $B_q(t)$ use coordinates normalized to $0$--$1000$ along each image dimension.
We convert the two box corners directly to pixel coordinates as
\begin{equation}
\begin{aligned}
x_a^{\mathrm{train}}&=512x_a^{\mathrm{ann}}/1000,\\
y_a^{\mathrm{train}}&=384y_a^{\mathrm{ann}}/1000,
\qquad a\in\{1,2\}.
\end{aligned}
\label{eq:supp_coordinate_transform}
\end{equation}
Here, the superscripts $\mathrm{ann}$ and $\mathrm{train}$ denote normalized annotation coordinates and pixel coordinates in the preprocessed videos, respectively.
Coordinates $(x,y)$ specify column and row, corresponding to mask indices $(w,h)$.

This conversion maps each annotated box $B_q(t)$ to $\widetilde B_q(t)$ in the $512\times384$-pixel video frame.
This region is empty outside the annotated event interval or when no valid box is annotated at that frame.
Taking the union of these regions within the preprocessed image gives the binary video-space event mask $M_t$ in Eq.~\ref{eq:event_video_mask}.
Pixels inside any annotated region are one, and all others are zero.

\par\addvspace{4pt}\noindent\phantomsection\textbf{Temporal Union and Spatial Averaging.}\ 
The Wan2.2-TI2V-5B VAE compresses time by a factor of 4 and each spatial dimension by a factor of 16.
The initial conditioning frame has index 0.
We exclude this frame and group the remaining masks by frame indices 1--4, 5--8, 9--12, and so on, with four frames per group and no overlap.
Each group corresponds to one latent frame $\tau$, and $\mathcal T_\tau$ contains its four video-frame indices.
\begin{equation}
\mathcal T_\tau=\{4\tau-3,\,4\tau-2,\,4\tau-1,\,4\tau\},\qquad \tau\geq1.
\end{equation}
Taking the union of these four masks produces the temporal-union mask $U_\tau$:
\begin{equation}
U_{\tau,h,w}=\max_{t\in\mathcal T_\tau}M_{t,h,w}.
\label{eq:supp_temporal_union}
\end{equation}
A pixel is therefore marked if it belongs to an annotated error region in any of the four frames.

Pixel indices $(h,w)$ and latent spatial indices $(i,j)$ start at 0.
For latent spatial position $(i,j)$, the corresponding $16\times16$ pixel bin is
\begin{equation}
\begin{aligned}
\mathcal S_{i,j}=\{(h,w):\;&16i\leq h<16(i+1),\\
&16j\leq w<16(j+1)\}.
\end{aligned}
\end{equation}
Averaging within each bin gives the latent coverage map $\widetilde W_\tau$:
\begin{equation}
\widetilde W_{\tau,i,j}
=\frac{1}{|\mathcal S_{i,j}|}
\sum_{(h,w)\in\mathcal S_{i,j}}U_{\tau,h,w}.
\label{eq:supp_latent_coverage}
\end{equation}
Each entry records the fraction of pixels marked in its bin.
The $512\times384$-pixel inputs produce a latent grid with width $W_z=32$ and height $H_z=24$.

\par\addvspace{4pt}\noindent\phantomsection\textbf{Spatial Dilation.}\ 
We apply the spatial maximum in Eq.~\ref{eq:event_latent_mapping} over a $5\times5$ latent neighborhood, expanding the support of $\widetilde W_\tau$ by two cells per side to obtain $W_\tau$.
At grid boundaries, the maximum uses only valid indices.
This operation preserves fractional weights while extending them to neighboring latent positions.
Rollback-based reconstruction adds noise to the real-video latents and denoises them, helping preserve the scene layout and the locations of corresponding objects and interactions.
This spatial correspondence supports sharing the event-guided weight map $W$ between the preferred and dispreferred samples.
The same spatial weights are applied across latent channels, with $W_{0,i,j}=0$ for the conditioning latent frame.
Only pairs with nonzero total weight are used for optimization.

\subsection{Spatial Dilation Radius Selection}
The VAE encoder spreads information from a local image region across neighboring latent positions.
To determine the spatial dilation neighborhood used in Sec.~\ref{sec:supp_mask_mapping}, we perturb a $16\times16$-pixel region in each of four test videos using the Wan2.2-TI2V-5B VAE.
We test a central and an off-center location separately in each video, yielding eight probes with one location perturbed per probe.
After $\mathcal P$, the videos have a resolution of $512\times384$ pixels, and pixel values are normalized to $[-1,1]$.
For each probe, we add independent Gaussian noise with mean 0 and standard deviation 0.02 to the selected region across all RGB channels in frames 1--4, immediately after the conditioning frame, and clip the perturbed pixel values to $[-1,1]$.
We encode the original and perturbed inputs using the posterior mean with the same latent normalization as training.
For a perturbation $\delta x$, the latent change is
\begin{equation}
\Delta z=\mathcal E\!\left(\mathcal P(x)+\delta x\right)
-\mathcal E\!\left(\mathcal P(x)\right).
\end{equation}
We sum its squared magnitude over channels and all latent frames to obtain the spatial response energy
\begin{equation}
E_{i,j}=\sum_{\tau=0}^{T_z-1}\|\Delta z_{\tau,i,j}\|_2^2.
\end{equation}

We map the perturbed region to the latent grid and mark every cell it overlaps.
Dilating the marked region by $r$ cells per side gives the binary mask $H^{(r)}$, with $H^{(r)}_{i,j}=1$ inside the dilated region and 0 elsewhere.
The energy coverage is the fraction of response energy within this mask:
\begin{equation}
\rho(r)=\frac{\sum_{i,j}H^{(r)}_{i,j}E_{i,j}}{\sum_{i,j}E_{i,j}}.
\label{eq:supp_energy_coverage}
\end{equation}
We evaluate radii from zero to four cells per side.
Figure~\ref{fig:vial_ablation}(d) shows the mean and standard deviation across the eight probes.
A radius of two cells is the smallest tested radius exceeding 99\% mean coverage, reaching 99.05\%.
We therefore use a $5\times5$ latent neighborhood, corresponding to two cells per side, for the spatial dilation in Sec.~\ref{sec:supp_mask_mapping}.

\section{Evaluation Protocols}
\label{sec:supp_evaluation}

\begin{table}[t]
\centering\fontsize{8}{9.5}\selectfont
\setlength{\tabcolsep}{4pt}\renewcommand{\arraystretch}{1.18}
\caption{The 75 in-domain queries grouped into 22 operation categories.}
\label{tab:supp_indomain_queries}
\begin{tabularx}{\columnwidth}{@{}Xr@{}}
\toprule
Operation category & Queries\\
\midrule
Attaching a pipette tip & 4\\
Ejecting a single-channel pipette tip & 4\\
Ejecting multichannel pipette tips & 4\\
Inserting and withdrawing a tip in a culture vessel & 4\\
Inserting and withdrawing a tip in a sample tube & 4\\
Inserting and withdrawing a tip in strip tubes & 4\\
Loading tubes into a centrifuge & 1\\
Opening and closing a centrifuge lid & 4\\
Opening and closing a tip box & 4\\
Picking up and placing a 50 mL tube holder & 4\\
Picking up and placing a large centrifuge tube & 4\\
Picking up and placing a magnetic rack & 4\\
Picking up and placing a microcentrifuge-tube rack & 1\\
Picking up and placing a multichannel pipette & 4\\
Picking up and placing a single-channel pipette & 3\\
Picking up and placing strip tubes & 3\\
Placing a microtube on a vortex mixer & 4\\
Removing and placing tubes in a magnetic rack & 2\\
Removing and replacing a culture-plate lid & 4\\
Removing and replacing strip-tube caps & 3\\
Removing tubes from a centrifuge & 2\\
Tilting a culture plate & 4\\
\midrule Total & 75\\
\bottomrule\end{tabularx}\end{table}

\begin{table*}[t]
\centering\fontsize{7.5}{9}\selectfont
\setlength{\tabcolsep}{3pt}
\caption{Video quality and consistency across three video generation seeds on the same 75 in-domain queries. Scores are averaged across queries for each seed; entries show the mean and sample standard deviation across seeds on separate lines. Temporal and Semantic denote Temporal Flickering and Overall Semantic Consistency, respectively. Higher scores are better. Best and second-best means are bold and underlined, respectively.}
\label{tab:supp_seed_quality}\label{tab:supp_seed_align}\label{tab:supp_seed_score}
\begin{tabularx}{\textwidth}{@{}l*{9}{>{\centering\arraybackslash}X}@{}}\toprule
& \multicolumn{5}{c}{VBench} & VideoAlign & \multicolumn{3}{c}{VideoScore2}\\
\cmidrule(lr){2-6}\cmidrule(lr){7-7}\cmidrule(lr){8-10}
Method & Background & Motion & Subject & Temporal & Semantic & Overall & VQ & TA & PC\\\midrule
Base & \shortstack{93.576\\$\pm 0.972$} & \shortstack{97.451\\$\pm 0.610$} & \shortstack{88.031\\$\pm 1.595$} & \shortstack{96.145\\$\pm 0.887$} & \shortstack{\textbf{22.706}\\$\pm 0.547$} & \shortstack{1.928\\$\pm 0.102$} & \shortstack{3.495\\$\pm 0.104$} & \shortstack{3.314\\$\pm 0.095$} & \shortstack{3.213\\$\pm 0.064$}\\
SFT & \shortstack{96.092\\$\pm 0.226$} & \shortstack{98.963\\$\pm 0.169$} & \shortstack{93.133\\$\pm 0.484$} & \shortstack{96.850\\$\pm 0.191$} & \shortstack{21.820\\$\pm 0.111$} & \shortstack{2.414\\$\pm 0.010$} & \shortstack{3.758\\$\pm 0.040$} & \shortstack{3.268\\$\pm 0.114$} & \shortstack{3.326\\$\pm 0.036$}\\
DPO & \shortstack{\underline{96.215}\\$\pm 0.040$} & \shortstack{98.957\\$\pm 0.042$} & \shortstack{\textbf{93.712}\\$\pm 0.299$} & \shortstack{\underline{97.178}\\$\pm 0.143$} & \shortstack{21.731\\$\pm 0.158$} & \shortstack{2.412\\$\pm 0.031$} & \shortstack{3.756\\$\pm 0.084$} & \shortstack{3.181\\$\pm 0.044$} & \shortstack{3.289\\$\pm 0.091$}\\
cIPO & \shortstack{95.984\\$\pm 0.311$} & \shortstack{98.942\\$\pm 0.183$} & \shortstack{92.638\\$\pm 1.124$} & \shortstack{96.769\\$\pm 0.219$} & \shortstack{21.750\\$\pm 0.163$} & \shortstack{2.357\\$\pm 0.051$} & \shortstack{\underline{3.761}\\$\pm 0.077$} & \shortstack{3.231\\$\pm 0.034$} & \shortstack{3.316\\$\pm 0.071$}\\
DenseDPO & \shortstack{96.028\\$\pm 0.269$} & \shortstack{98.962\\$\pm 0.173$} & \shortstack{92.686\\$\pm 1.065$} & \shortstack{96.804\\$\pm 0.208$} & \shortstack{21.740\\$\pm 0.166$} & \shortstack{\underline{2.492}\\$\pm 0.076$} & \shortstack{3.749\\$\pm 0.068$} & \shortstack{\underline{3.355}\\$\pm 0.092$} & \shortstack{\underline{3.388}\\$\pm 0.044$}\\
LocalDPO & \shortstack{96.159\\$\pm 0.340$} & \shortstack{\underline{99.005}\\$\pm 0.181$} & \shortstack{92.963\\$\pm 1.064$} & \shortstack{96.900\\$\pm 0.221$} & \shortstack{21.846\\$\pm 0.070$} & \shortstack{1.892\\$\pm 0.107$} & \shortstack{3.720\\$\pm 0.035$} & \shortstack{3.335\\$\pm 0.045$} & \shortstack{3.293\\$\pm 0.042$}\\
\rowcolor{oursrowgray}
VIAL & \shortstack{\textbf{96.341}\\$\pm 0.029$} & \shortstack{\textbf{99.026}\\$\pm 0.023$} & \shortstack{\underline{93.664}\\$\pm 0.237$} & \shortstack{\textbf{97.313}\\$\pm 0.158$} & \shortstack{\underline{21.889}\\$\pm 0.156$} & \shortstack{\textbf{2.517}\\$\pm 0.022$} & \shortstack{\textbf{3.837}\\$\pm 0.034$} & \shortstack{\textbf{3.366}\\$\pm 0.034$} & \shortstack{\textbf{3.426}\\$\pm 0.035$}\\
\bottomrule\end{tabularx}\end{table*}

\subsection{In-domain Video Quality and Consistency}
\label{sec:supp_video_consistency}
\label{sec:supp_generation_settings}
We construct the in-domain evaluation set from FineBio test-set clips whose initial frames clearly show all objects involved in the manipulation.
The eligible clips cover 22 laboratory operation categories.
To balance category representation and reduce bias toward a few overrepresented categories, we randomly select four eligible clips per category, or all eligible clips when fewer than four are available.
This yields 75 queries, with the number in each category reported in Table~\ref{tab:supp_indomain_queries}.

For each query, all methods generate a video conditioned on the same initial frame and manipulation instruction.
Each generated video contains 121 frames at 24 frames per second (FPS).
We evaluate the generated videos using VBench, VideoAlign, and VideoScore2, as detailed below, and report the 75-query average for each metric.
\par\addvspace{4pt}\noindent\textbf{VBench~\cite{vbench}.}\ We report Background Consistency, Motion Smoothness, Subject Consistency, Temporal Flickering, and Overall Semantic Consistency.
Overall Semantic Consistency measures agreement with the instruction.
We report scores on a 0--100 scale, with higher scores indicating better performance. We follow the metric-specific frame sampling in the VBench implementation: background consistency, subject consistency, and temporal flickering use all decoded frames; motion smoothness reconstructs intervening frames from every other frame and compares them with the originals; overall semantic consistency uses eight frames sampled from the centers of evenly spaced temporal segments.
\par\addvspace{4pt}\noindent\textbf{VideoAlign~\cite{flowdpo}.}\ VideoAlign provides an Overall reward combining visual quality, motion quality, and text--video alignment.
Frames are sampled uniformly across each video at 2 FPS using the evaluator's sampling configuration.
\par\addvspace{4pt}\noindent\textbf{VideoScore2~\cite{videoscore2}.}\ VideoScore2 evaluates Visual Quality (VQ), Text Alignment (TA), and Physical/Common-sense Consistency (PC).
VQ covers clarity, motion smoothness, and visual artifacts; TA measures agreement with the instruction; PC assesses the plausibility of objects, motion, and interactions.
We compute the expected rating from the predicted probabilities over scores 1--5.
VideoScore2 samples frames across each video at a target rate of 2 FPS using its video processor.

\par\addvspace{4pt}\noindent\phantomsection\textbf{Sensitivity to Video Generation Seeds.}\ 
We generate videos for the same 75 queries using three different random seeds, keeping the model configuration fixed across seeds for each metric.
For VBench, VideoAlign, and VideoScore2, we average scores across the 75 queries for each seed and report the mean and sample standard deviation across seeds in Table~\ref{tab:supp_seed_quality}.
VIAL achieves the highest mean on seven of the nine metrics and the second-highest on Subject Consistency and Overall Semantic Consistency, supporting its performance across different video generation seeds.

\subsection{In-domain Laboratory Benchmark}
\label{sec:supp_indomain_benchmark}\label{sec:supp_query_inventory}

\begin{figure}[t]
\centering
\includegraphics[width=0.78\columnwidth]{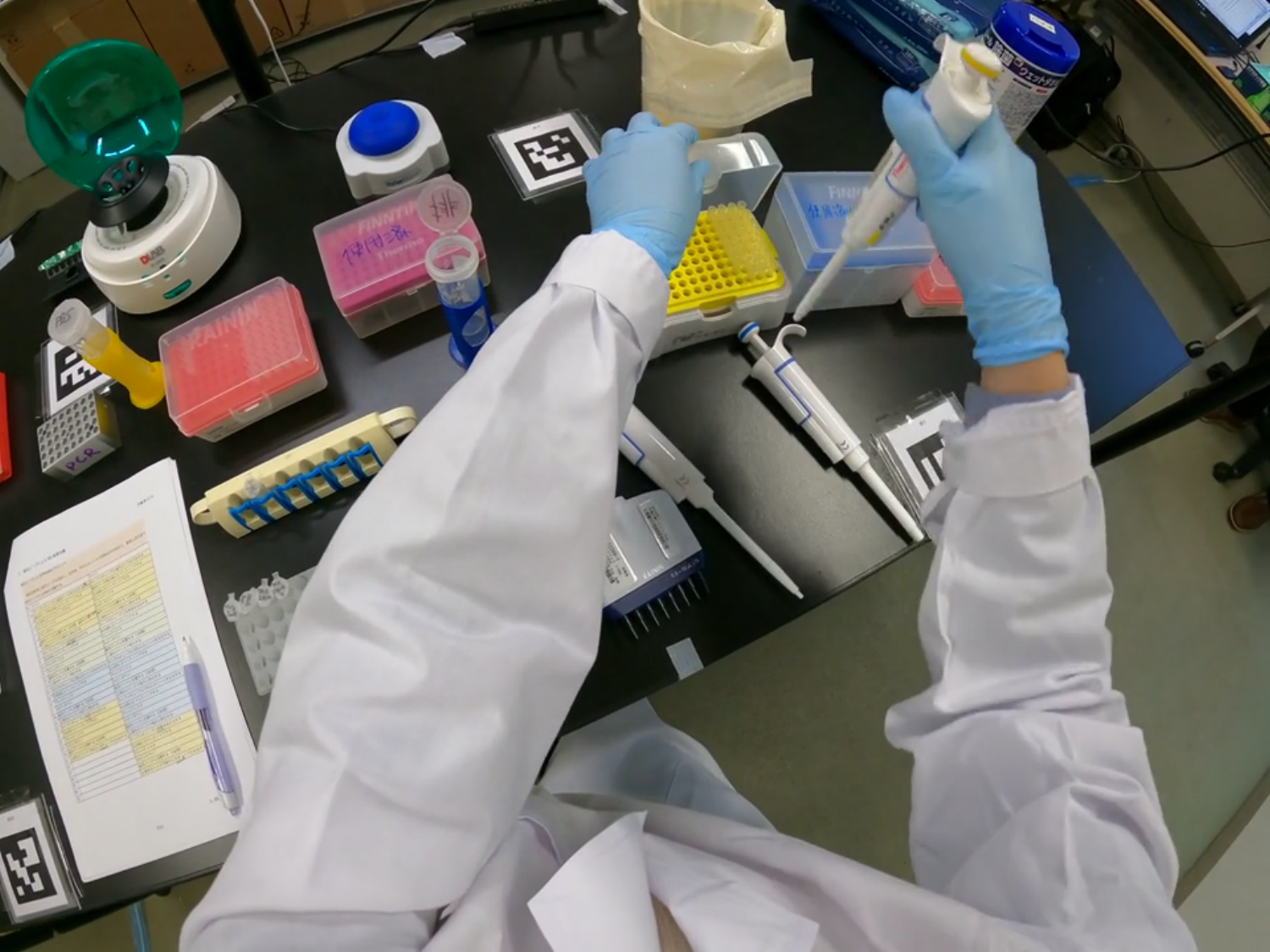}
\par\smallskip
\begin{minipage}{\columnwidth}
\ttfamily\fontsize{6}{7}\selectfont
\textbf{Prompt.} First-person laboratory video. A person holds a pipette in their right hand. The pipette has a white body and a white top button bearing a yellow label. The person inserts the lower end of the pipette into a tip in an open tip box with a yellow interior, presses down to attach the tip, and then lifts the pipette away from the box with the tip attached.
\end{minipage}

\caption{An example task from the in-domain laboratory benchmark: attaching a pipette tip.
The initial frame and task-specific manipulation instruction jointly condition video generation; the instruction also guides construction of the task-specific rubric.}
\label{fig:supp_benchmark_example}
\end{figure}

\begin{figure*}[tp]
\centering
\begin{minipage}{\textwidth}
\refstepcounter{suppprompt}
\label{prompt:supp_instruction}
\caption*{Prompt~\thesuppprompt. Instruction generation.}
{\ttfamily\fontsize{6}{7}\selectfont\textbf{User}}\par
\begin{lstlisting}[style=suppprompt]
Inspect the timestamped frames of this first-person wet-laboratory video from beginning to end. Independently identify the actual instruments, action, and observable outcome; do not substitute dataset action labels for visual evidence. Accept only a clear, complete, independently describable short action with a beginning, a core operation, and a clear ending. Opening or closing a lid, attaching a tip, inserting into or withdrawing from a tube or well, and loading or removing a tube may each constitute an independent action; a complete experimental procedure is not required. Reject clips if the instrument or critical contact region remains unclear, the shot changes, the action is incomplete, or the viewpoint is not first-person.

For an accepted clip, write a manipulation instruction based only on visible evidence, using standard wet-laboratory terms such as pipette, tip box, centrifuge tube, and culture plate. Do not call a tip box merely a red box, describe a pipette entering a container as aspirating or dispensing liquid, or invent invisible liquid volumes, contents, button settings, or outcomes. Describe the visible subject, instruments, action, and observable outcome concisely and specifically, without judgments or negative constraints.

Return JSON using the fields below. Choose one listed value for decision and view. For a rejected clip, set task and prompt to null and explain the rejection in reason.
{
  "decision": "accept|reject",
  "view": "ego|other|uncertain",
  "task": "specific action",
  "prompt": "First-person laboratory video. ...",
  "evidence": "timestamped evidence of the beginning, operation, and observable outcome",
  "uncertain_details": "unconfirmed details excluded from the instruction",
  "reason": "reason for acceptance or rejection"
}

Time [timestamp in seconds]
[reference-video frame]
[repeat timestamp and image for each supplied frame]
\end{lstlisting}
\end{minipage}
\end{figure*}

\begin{figure*}[tp]
\centering
\begin{minipage}{\textwidth}
\refstepcounter{suppprompt}
\label{prompt:supp_rubric}
\caption*{Prompt~\thesuppprompt. Task-specific rubric generation.}
{\ttfamily\fontsize{6}{7}\selectfont\textbf{System}}\par
\begin{lstlisting}[style=suppprompt]
Create task-specific rubrics for Instruction Alignment using only the manually reviewed manipulation instructions and the provided scoring protocol. Do not modify the manipulation instructions or use generated or reference videos.

Return JSON {cases:[{id,prompt_en,instruction_alignment:[{id,rule,requirement_en,prompt_quote}]}]}. Copy each manipulation instruction unchanged into prompt_en. Number checklist items C1, C2, ... within each task. Allowed rule categories are object_count, spatial_relation, specified_attribute, interaction, and minor_secondary. Link each item to the corresponding error category and deduction rules in the scoring protocol shared across tasks. Every prompt_quote must be a nonempty exact substring of the manipulation instruction.

Cover the explicitly specified objects, colors, acting hand, relative positions, interaction stages, and observable outcome. Checklist items may cover different stages of an operation, but must not duplicate the same requirement. If one underlying error causes multiple checklist items to fail, deduct for that error only once within Instruction Alignment. Do not add requirements for unobservable outcomes, unspecified standard operating procedures, liquid properties, unstated object counts, operation speed, or perfect execution.

Authenticity uses three visual-defect severity levels shared across all tasks: minor, significant, and critical. Do not generate task-specific Authenticity checklist items. Follow the provided scoring protocol.
\end{lstlisting}
{\ttfamily\fontsize{6}{7}\selectfont\textbf{User}}\par
\begin{lstlisting}[style=suppprompt]
{
  "prompts": [
    {"id": "[task identifier]", "prompt_en": "[manually reviewed manipulation instruction]"}
  ],
  "protocol": [shared scoring protocol]
}
\end{lstlisting}
\end{minipage}
\end{figure*}

\begin{figure*}[p]
\centering
\begin{minipage}{\textwidth}
\refstepcounter{suppprompt}
\label{prompt:supp_evaluation}
\lstdefinestyle{compactprompt}{style=suppprompt,basicstyle=\ttfamily\fontsize{6}{6.72}\selectfont,aboveskip=2pt,belowskip=2pt}
\caption*{Prompt~\thesuppprompt. In-domain video evaluation and scoring protocol.}
{\ttfamily\fontsize{6}{7}\selectfont\textbf{System}}\par
\phantomsection\label{par:supp_eval_output}
\begin{lstlisting}[style=compactprompt]
Evaluate the generated video for Authenticity and Instruction Alignment without access to the model identity or a reference video. Identify errors, provide visual evidence, and assign deductions using the supplied scoring protocol. Software computes the final score for each axis; do not return numeric scores or a combined score.

Use the manipulation instruction and its manually reviewed task-specific checklist. Evaluate every Instruction Alignment checklist item. Do not infer unobserved completion, invisible liquids or outcomes, unspecified laboratory procedures, or operator skill. Authenticity assesses generated visual defects, not task completion, normal occlusion, or normal motion blur. Sampling labels are not generated video content.

Return JSON {case_id,video_duration_s,validity:valid|invalid,checks:{instruction_alignment:[{id,status:pass|fail|not_demonstrated,evidence_en}]},events:{instruction_alignment:[{failure_id,criterion_ids,rule,deduction,start_s,end_s,observation_en,anchor_reason_en}],authenticity:[{failure_id,criterion_ids:[],rule:minor|significant|critical,deduction,start_s,end_s,observation_en,anchor_reason_en}]}}.

Link every failed or not-demonstrated checklist item to at least one identified error. One error may affect multiple checklist items, and one checklist item may be affected by multiple distinct errors. Within each axis, record and deduct for the same underlying error only once, even when it spans multiple frames or checklist items. Use the corresponding checklist rule for each Instruction Alignment error. For Authenticity errors, leave criterion_ids empty and select minor, significant, or critical according to the shared visual-defect criteria.

If both the core objects and core interaction are absent and the scene is entirely unrelated, record a single unrelated_scene error with a deduction of 10 for Instruction Alignment. Link it to the affected checklist items and do not add other deductions on that axis. Assess Authenticity separately. Use only deductions allowed by the scoring protocol, and provide the observed evidence and rationale for each deduction.
\end{lstlisting}
{\ttfamily\fontsize{6}{7}\selectfont\textbf{Shared scoring protocol}}\par
\phantomsection\label{par:supp_scoring_protocol}
\begin{lstlisting}[style=compactprompt]
Protocol:
{
  "rules": {
    "instruction_alignment": {
      "object_count": {"deductions": [3, 4, 5], "description": "Mismatch in the number of key objects explicitly required by the instruction. 3: one local count mismatch; 4: multiple count mismatches; 5: the overall count configuration of the key object group is incorrect. Count task objects only, not irrelevant background objects."},
      "spatial_relation": {"deductions": [3, 4, 5], "description": "Incorrect relative positions of key objects. 3: a local relational deviation; 4: the main target relation is incorrect; 5: the core spatial configuration is entirely reversed or incorrect."},
      "specified_attribute": {"deductions": [2, 3, 4], "description": "Mismatch in explicitly specified object attributes. 2: one local attribute mismatch; 3: a main attribute of a key object is incorrect; 4: multiple key attributes are incorrect."},
      "interaction": {"deductions": [2, 3, 4], "description": "Mismatch in the required object interaction. 2: partly completed, with a clear substage missing; 3: the interaction target or manner is incorrect; 4: the core interaction is entirely absent."},
      "minor_secondary": {"deductions": [1, 2], "description": "Positional or attribute mismatch of secondary objects. 1: one minor deviation; 2: a clear deviation still confined to secondary objects."},
      "unrelated_scene": {"deductions": [10], "description": "Deduct 10 when both the core objects and core interaction are absent and the scene is entirely unrelated. Record one error linked to the affected checklist items and do not add other Instruction Alignment deductions. Assess Authenticity separately."}
    },
    "authenticity": {
      "critical": {"deductions": [7, 8, 9], "description": "Damage to subject structure or anatomical integrity, clear logical or physical incoherence, or generative artifacts that disrupt the subject. 7: severe local damage, but the subject remains recognizable; 8: seriously impaired interpretation of the subject; 9: the subject is largely unrecognizable."},
      "significant": {"deductions": [4, 5, 6], "description": "Subject distortion, material fusion or duplication, key-region blur, or clear incoherence of secondary objects. 4: one significant flaw; 5: multiple affected regions; 6: flaws broadly affect the main objects."},
      "minor": {"deductions": [1, 2, 3], "description": "Minor lighting or composition issues, noise or blur in secondary regions, or minor artifacts. 1: an isolated minor flaw; 2: multiple minor flaws; 3: a persistent flaw that does not disrupt the subject."}
    }
  },
  "formula": "score = max(0, 10 - sum(unique accepted failure deductions))",
  "band_descriptions": {
    "instruction_alignment": {"9-10": "Objects, relations, attributes, and interactions are almost entirely correct.", "7-8": "Core relations are correct, with local deviations.", "5-6": "The main subject is correct, but interactions or relations are clearly incorrect.", "3-4": "Core relations or object counts are seriously incorrect.", "0-2": "Entirely unrelated or severely unsuccessful."}
  },
  "band_policy": "Score-band descriptions are for consistency checking only. The deduction formula determines the final score; do not adjust it again based on an overall impression.",
  "no_double_count": "Within each axis, merge the same underlying error into one event, even when it spans multiple frames or checklist items. One event may link to multiple checklist items; distinct errors affecting the same item may be recorded separately. Do not deduct per frame. Report Authenticity and Instruction Alignment separately.",
  "not_assessable": "Mark video, decoding, or sampling failures as invalid and retry; do not assign zero. If the video never demonstrates the required core operation, mark it not_demonstrated and apply the corresponding Instruction Alignment deduction. Do not infer off-screen completion. Do not score unspecified invisible details.",
  "temporal_evidence": "Cite time intervals and concrete visual evidence from the supplied generated-video frames. Do not use reference-video timestamps as generated-video timestamps.",
  "authenticity_scope": "Do not deduct for slow or unskilled operation, violation of unspecified laboratory procedures, or unknown experimental results. Assess visible generated defects in structure, material, clarity, or logic. Real occlusion and normal motion blur are not automatically generative defects.",
  "viewpoint_policy": "When the instruction specifies a first-person viewpoint, evaluate it under specified_attribute. Apply the same rule consistently across cases and justify the severity."
}
\end{lstlisting}
{\ttfamily\fontsize{6}{7}\selectfont\textbf{User}}\par
\begin{lstlisting}[style=compactprompt]
{
  "case_id": "[task identifier]",
  "prompt": "[manipulation instruction]",
  "rubric": [manually reviewed task-specific checklist],
  "video_duration_s": [video duration in seconds]
}
Frame time [timestamp in seconds]s
[corresponding video frame]
[repeat timestamp and image for each supplied frame]
\end{lstlisting}
\end{minipage}
\end{figure*}

We build a task-specific laboratory benchmark on the same 75 in-domain queries to assess Authenticity and Instruction Alignment.
Each task has a specific manipulation instruction and a corresponding task-specific rubric.
The evaluator assesses each generated video against its task-specific instruction and rubric using a shared evaluation prompt and scoring protocol.

\par\addvspace{4pt}\noindent\phantomsection\label{par:supp_instruction}\textbf{Benchmark Instruction Construction.}\ 
We use gpt-6.1-sol with Prompt~\ref{prompt:supp_instruction} to identify suitable reference clips and draft their manipulation instructions.
A reference clip is accepted if it shows a complete, independently describable manipulation from a first-person viewpoint, with clearly visible instruments and the relevant contact region.
The manipulation must have an identifiable beginning, core operation, and observable outcome; it need not constitute a complete experimental procedure.
Examples include opening a lid, attaching a pipette tip, or inserting a pipette into a tube.
Clips are rejected if the instruments or contact region remain unclear, the video contains a shot change, the manipulation is incomplete, or the viewpoint is not first-person.
We manually review and revise each instruction before using it for video generation in Sec.~\ref{sec:supp_video_consistency}.
Figure~\ref{fig:supp_benchmark_example} shows the initial frame and manipulation instruction for a pipette-tip attachment task.

\par\addvspace{4pt}\noindent\phantomsection\textbf{Rubric.}\ 
We use gpt-6.1-sol with Prompt~\ref{prompt:supp_rubric} to convert each manually reviewed manipulation instruction into a task-specific checklist for Instruction Alignment.
Each checklist item is linked to the error categories and deduction rules shared across tasks.
Authenticity is assessed using shared visual-defect criteria.
We manually review each checklist before using it for evaluation.
Table~\ref{tab:supp_benchmark_example} lists the checklist for the pipette-tip attachment example in Fig.~\ref{fig:supp_benchmark_example}.

\begin{table*}[!t]
\begin{minipage}[t]{\columnwidth}
\centering
\begingroup\fontsize{8.5}{10}\selectfont

\setlength{\tabcolsep}{3pt}
\renewcommand{\arraystretch}{1.05}
\caption{Instruction-specific checklist for the pipette-tip attachment example in Fig.~\ref{fig:supp_benchmark_example}. C1--C3 check specified attributes, C4 the visible insertion relation, and C5 completion of the tip-attachment sequence.}
\label{tab:supp_benchmark_example}
\begin{tabular}{@{}l>{\raggedright\arraybackslash}p{0.84\columnwidth}@{}}
\toprule
\textbf{Check} & \textbf{Required evidence}\\
\midrule
C1 & The video is shown from a first-person viewpoint.\\
C2 & The pipette has a white body and a white top button bearing a yellow label.\\
C3 & The pipette is held in the right hand, and the tip box is open with a yellow interior.\\
C4 & The video clearly shows the lower end of the pipette inserted into a tip in the open tip rack.\\
C5 & The person completes the tip-attachment sequence: inserting the pipette into a tip, pressing down to attach it, and lifting the pipette away from the rack with the tip attached.\\
\bottomrule
\end{tabular}
\endgroup
\end{minipage}\hfill
\begin{minipage}[t]{\columnwidth}
\centering\fontsize{7.5}{9}\selectfont
\setlength{\tabcolsep}{3pt}
\caption{In-domain laboratory benchmark results across three video generation seeds on the same 75 queries. Scores are averaged across queries for each seed; entries report the mean $\pm$ sample standard deviation across seeds on a 0--10 scale. Higher scores are better. Best and second-best means are bold and underlined, respectively.}
\label{tab:supp_seed_dual}
\begin{tabularx}{\columnwidth}{@{}l*{2}{>{\centering\arraybackslash}X}@{}}\toprule
Method & Authenticity & Instruction alignment\\\midrule
Base & 6.405 $\pm 1.052$ & 6.318 $\pm 0.803$\\
SFT & 9.101 $\pm 0.603$ & 8.032 $\pm 0.199$\\
DPO & 9.249 $\pm 0.078$ & 7.963 $\pm 0.166$\\
cIPO & 9.205 $\pm 0.605$ & \underline{8.126} $\pm 0.132$\\
DenseDPO & 9.229 $\pm 0.285$ & 7.995 $\pm 0.110$\\
LocalDPO & \underline{9.434} $\pm 0.332$ & 8.019 $\pm 0.334$\\
\rowcolor{oursrowgray}
VIAL & \textbf{9.458} $\pm 0.259$ & \textbf{8.218} $\pm 0.092$\\
\bottomrule\end{tabularx}
\end{minipage}
\par\medskip

\centering\fontsize{7.5}{9}\selectfont
\setlength{\tabcolsep}{3pt}
\caption{LabInstruct L1: mean $\pm$ sample standard deviation across three generation seeds (shown on separate lines). Bold and underlined values denote the highest and second-highest means, respectively.}
\label{tab:supp_seed_l1}
\begin{tabularx}{\textwidth}{@{}l*{9}{>{\centering\arraybackslash}X}@{}}\toprule
Method & Object & Action & State & Physical & Core & Comp. & Scene & Safety & Overall\\\midrule
Base & \shortstack{83.496\\$\pm 1.866$} & \shortstack{33.858\\$\pm 2.378$} & \shortstack{54.834\\$\pm 2.445$} & \shortstack{74.765\\$\pm 0.201$} & \shortstack{55.552\\$\pm 1.808$} & \shortstack{9.824\\$\pm 2.684$} & \shortstack{\textbf{92.818}\\$\pm 1.833$} & \shortstack{89.024\\$\pm 1.076$} & \shortstack{8.118\\$\pm 2.213$}\\
SFT & \shortstack{\textbf{88.817}\\$\pm 1.742$} & \shortstack{36.296\\$\pm 2.444$} & \shortstack{59.116\\$\pm 2.287$} & \shortstack{\underline{79.756}\\$\pm 1.982$} & \shortstack{59.459\\$\pm 2.002$} & \shortstack{14.295\\$\pm 2.173$} & \shortstack{\underline{92.141}\\$\pm 1.307$} & \shortstack{\underline{94.173}\\$\pm 0.939$} & \shortstack{12.169\\$\pm 2.073$}\\
DPO & \shortstack{\underline{88.026}\\$\pm 0.631$} & \shortstack{37.101\\$\pm 2.911$} & \shortstack{58.819\\$\pm 2.886$} & \shortstack{77.981\\$\pm 2.064$} & \shortstack{59.115\\$\pm 1.997$} & \shortstack{14.770\\$\pm 3.254$} & \shortstack{91.192\\$\pm 1.539$} & \shortstack{92.412\\$\pm 2.484$} & \shortstack{12.884\\$\pm 3.699$}\\
cIPO & \shortstack{87.859\\$\pm 0.597$} & \shortstack{\underline{38.466}\\$\pm 2.880$} & \shortstack{59.518\\$\pm 0.806$} & \shortstack{79.011\\$\pm 1.211$} & \shortstack{\underline{60.105}\\$\pm 1.481$} & \shortstack{\underline{15.989}\\$\pm 3.457$} & \shortstack{91.192\\$\pm 0.469$} & \shortstack{93.225\\$\pm 1.173$} & \shortstack{\underline{14.134}\\$\pm 3.451$}\\
DenseDPO & \shortstack{87.376\\$\pm 0.339$} & \shortstack{37.047\\$\pm 5.555$} & \shortstack{58.808\\$\pm 3.132$} & \shortstack{78.767\\$\pm 3.721$} & \shortstack{59.249\\$\pm 3.360$} & \shortstack{14.973\\$\pm 5.590$} & \shortstack{91.734\\$\pm 2.347$} & \shortstack{93.089\\$\pm 2.263$} & \shortstack{13.098\\$\pm 5.245$}\\
LocalDPO & \shortstack{87.770\\$\pm 0.512$} & \shortstack{36.932\\$\pm 2.390$} & \shortstack{\underline{59.809}\\$\pm 1.441$} & \shortstack{78.948\\$\pm 1.830$} & \shortstack{59.465\\$\pm 1.631$} & \shortstack{14.905\\$\pm 3.017$} & \shortstack{90.515\\$\pm 1.242$} & \shortstack{93.767\\$\pm 3.409$} & \shortstack{12.822\\$\pm 3.534$}\\
\rowcolor{oursrowgray}
VIAL & \shortstack{86.992\\$\pm 1.514$} & \shortstack{\textbf{38.506}\\$\pm 4.508$} & \shortstack{\textbf{60.681}\\$\pm 1.628$} & \shortstack{\textbf{79.919}\\$\pm 1.619$} & \shortstack{\textbf{60.399}\\$\pm 2.591$} & \shortstack{\textbf{16.802}\\$\pm 5.363$} & \shortstack{92.005\\$\pm 2.046$} & \shortstack{\textbf{94.444}\\$\pm 0.235$} & \shortstack{\textbf{14.678}\\$\pm 4.587$}\\
\bottomrule\end{tabularx}
\end{table*}

\par\addvspace{4pt}\noindent\phantomsection\label{par:supp_eval_prompt}\label{par:supp_eval_sampling}\textbf{Evaluation.}\ 
We assess the same 75 queries using gpt-6.1-sol with generated-video frames sampled at regular 4-FPS intervals from the first frame, with the final frame additionally included if needed. Authenticity and Instruction Alignment are scored separately on a 0--10 scale.
The prompts and scoring protocol are provided in Prompt~\ref{prompt:supp_evaluation}.

A failed insertion may violate both C4 and C5 but is counted once per axis; a successful insertion can satisfy C4 while failure to complete tip attachment violates C5.

The score for task $i$, evaluation axis $a$, and pass $r$ is computed as
\begin{equation}
\label{eq:supp_indomain_score}
R_{i,a}^{(r)}=\max\left(0,10-\sum_{e\in\mathcal F_{i,a}^{(r)}}\delta_e\right),
\end{equation}
where $\mathcal F_{i,a}^{(r)}$ contains unique accepted errors and $\delta_e$ is the assigned deduction.
Each video is evaluated in three passes with the same frozen checklist. For each axis, we compute the 75-query average within each pass and then average the three pass-level results.

\par\addvspace{4pt}\noindent\phantomsection\textbf{Sensitivity to Video Generation Seeds.}\ 
We generate videos for the same 75 queries using three different random seeds, keeping the model configuration fixed across seeds.
For Authenticity and Instruction Alignment, we average scores across the 75 queries for each seed and report the mean and sample standard deviation across seeds in Table~\ref{tab:supp_seed_dual}.
VIAL achieves the highest mean on both metrics, with Authenticity and Instruction Alignment scores of 9.458 and 8.218, respectively, supporting its performance across different video generation seeds.

\subsection{LabInstruct Evaluation}
\label{sec:supp_procedural_evaluation}

\par\addvspace{4pt}\noindent\phantomsection\textbf{Evaluation Tasks.}\ 
We evaluate 82 LabInstruct L1 tasks~\cite{labinstruct}, whose four-second operations are closer in duration to our training clips than the twelve-second L2 procedures.
From the 101 L1 tasks, we exclude 11 FineBio-derived tasks that overlap with our training data, seven with source-content mismatches, and one whose annotated interval extends beyond the available source video.
Following LabInstruct's video generation settings, each test video contains 97 frames at 24 FPS.

\par\addvspace{4pt}\noindent\phantomsection\textbf{Evaluation.}\ 
Following LabInstruct's checklist-based evaluation protocol, we use gpt-6.1-sol with high reasoning effort to assess generated-video frames sampled at 4 FPS.
We follow LabInstruct's scoring rules for the four core dimensions, completion factor, scene-consistency and visual-safety gates, and Overall score.
To reduce the effect of randomness in LLM-based scoring, we evaluate each generated video three times using the same checklist.
We average scores over the three evaluation passes and the 82 tasks, reporting results on a 0--100 scale.

\par\addvspace{4pt}\noindent\phantomsection\textbf{Sensitivity to Video Generation Seeds.}\ 
We generate videos for the same 82 tasks using three different random seeds, keeping the model configuration fixed across seeds.
For each seed, we average scores over tasks and three evaluation passes, then report the mean and sample standard deviation across seeds in Table~\ref{tab:supp_seed_l1}.
VIAL achieves the highest mean on seven of the nine metrics, including Completion and Overall scores of 16.802 and 14.678, respectively.

\end{document}